%% file: main.tex
\documentclass[10pt,journal]{IEEEtran}
\input{preamble}

\hypersetup{pdftitle={Regularized Online Residual RL for High-Dimensional Action Chunks},pdfauthor={Minsung Yoon, Yonghoon Dong, Seonil Son, Seongmin Lee, Jeongwon Pyo, Sung-Eui Yoon}}
\begin{document}
\bstctlcite{IEEEexample:BSTcontrol}
\title{Regularized Online Residual RL\\for High-Dimensional Action Chunks}
\author{\paperauthors}

\maketitle
\begin{abstract}
Reinforcement learning improves pretrained vision-language-action (VLA) policies beyond behavioral cloning, with residual learning facilitating efficient adaptation of frozen policies.
However, sparse coverage of high-dimensional action-chunk spaces makes policy optimization vulnerable to exploiting overestimated Q-values, while costly VLA computation and experience collection also constrain improvement within wall-clock budgets.
We introduce \textit{Regularized Residual Learning for Action Chunks (RRL-AC)}, combining regularized residual learning with asynchronous infrastructure.
In-sample bootstrapping and conservative critic regularization mitigate unreliable value propagation and overestimation, while prior-supported ensemble pessimism and adaptive anchoring regulate policy updates.
Asynchronous execution boosts experience throughput by 3.1$\times$, while offloading VLA computation and caching compact outputs increase update throughput by 87$\times$.
Under matched three-hour budgets, we outperform the base policy across six DexJoCo tasks with 264- and 528-dimensional (D) action chunks, whereas baselines show limited gains or substantial degradation.
We analyze the effects of regularization, chunk dimensionality, and experience supply, and validate real-world applicability with 580D action chunks, raising bimanual kettle assembly success from 33.3\% to 80.0\%.
\end{abstract}
\vspace{-0.6cm}
\setlength{\textfloatsep}{6pt}
\input{sections/01_introduction}
\input{sections/02_related_work}
\input{sections/03_problem}
\input{sections/03_method}

\input{sections/04_system}
\input{sections/05_experiments}

\input{sections/06_discussion}
\bibliographystyle{IEEEtran}
\bibliography{references}
\end{document}


\bstctlcite{IEEEexample:BSTcontrol}
\title{Supplementary Material: \\ Regularized Online Residual RL \\ for High-Dimensional Action Chunks}
\author{\paperauthors}
\maketitle

This supplementary material provides experimental protocols,
implementation details, additional learning analyses, and
system performance characterization to complement the main paper.
We follow the notation of the main paper throughout.

\section{Experimental Setup}
\label{app:development}

This section describes the experimental configurations and
evaluation protocols used in Sec.~VI of the main paper.

\subsection{Simulation Setup}
\label{app:sim-setup}

\noindent\textbf{Robot and scene setups.}
The DexJoCo benchmark~\cite{dexjoco} uses single-arm and bimanual
robot setups, with each arm comprising a 7-DoF
Franka Panda manipulator equipped with a 16-DoF Allegro hand.
Fig.~\ref{fig:dexjoco-scene-variation} illustrates the six
simulation tasks and their scene variations, including table
height, task-object placement, and object orientation.
For each task, online RL training uses five initial scene
configurations, while evaluation covers these five training
scenes and 25 held-out scenes.

\input{figures/figS1}

\smallskip\noindent\textbf{Base policy.}
The simulation comparison uses a shared multi-task
GR00T N1.6 BC checkpoint~\cite{groot}.
We fine-tune the released N1.6-3B checkpoint jointly across
all six DexJoCo tasks using AdamW, a learning rate of
$10^{-4}$, a prediction horizon of 30, and $224\times224$
images.
We train for 60,000 optimizer steps with a global batch
size of 256, keeping the remaining hyperparameters at
their default values.
The BC prediction horizon is distinct from the execution
horizon $H$ for RL.

\smallskip\noindent\textbf{Cached feature representation.}
GR00T N1.6 produces VLM tokens $F(s)$ with a feature
dimension of 2,048 and an input-dependent sequence length
(e.g., 247 tokens for Microwave).
We mean-pool $F(s)$ along the token dimension to obtain
$z(s)$ and concatenate it with the 1,536-dimensional
proprioceptive feature $e(s)$, yielding a 3,584-dimensional
observation representation $x(s)$ for online learning.

\smallskip\noindent\textbf{Action representation and execution.}
For each arm, the action comprises a 3D end-effector
position, a 3D rotation vector, and 16 finger-joint
targets, yielding per-step action dimensions of $d=22$
for single-arm tasks and $d=44$ for bimanual tasks.
Unless otherwise specified, all methods use an execution
horizon of $H=12$ at a control frequency of 50\,Hz,
with action-chunk dimensions of $Hd=264$ and
$Hd=528$.

\smallskip\noindent\textbf{Reward and termination.}
Training uses a sparse terminal reward of 1 for task
success and 0 otherwise, without step penalties or dense
reward shaping.
Evaluation uses the simulator's task-success flag, with
unsuccessful terminations and timeouts counted as failures.

\smallskip\noindent\textbf{Computational resources.}
Unless otherwise specified, simulation-based online learning
experiments use a three-hour wall-clock budget with
two NVIDIA H100 GPUs for the learner, two H100 GPUs
for the drainer, and eight NVIDIA L40S GPUs for the
collectors.
Each collector hosts one simulation environment and
one actor server.
All online learning methods in the main simulation
comparison use the same infrastructure, GPU allocation,
and wall-clock budget.

\subsection{Evaluation Protocol}
\label{app:sim-eval}

\noindent\textbf{Policy evaluation.}
For each online learning method, we evaluate the final checkpoints
obtained at the end of the three-hour wall-clock training
budget with collection-time exploration disabled.
To account for stochastic action generation, each of the
30 evaluation scenes is evaluated with five distinct
policy-noise seeds for each of two training seeds.
The pretrained BC policy instead uses ten policy-noise seeds
per scene.
The same scene configurations are used across
all methods, yielding 300 evaluation episodes per
method--task pair.
Error bars represent pointwise 95\% Wilson confidence
intervals for the pooled episode outcomes under the
independent-trial assumption.

\smallskip\noindent\textbf{Intermediate-policy evaluation.}
During online learning, one collector periodically performs
rollouts with exploration disabled.
These episodes are also admitted to replay for training.
Success rates for these rollouts are computed over 15-minute
intervals to track policy improvement throughout training.

\begin{table}[t]
\centering\small
\begin{threeparttable}
\caption{Component configurations of the ablation variants
\\in Fig.~7 of the main paper.}
\label{tab:ablation-settings}
\definecolor{ablref}{HTML}{398879}
\setlength{\tabcolsep}{3pt}
\renewcommand{\arraystretch}{1.13}
\begin{tabular}{@{}lccccc@{}}
\toprule
\makecell[l]{Variant}
& \makecell[c]{In-sample\\boot.}
& \makecell[c]{Critic\\reg.}
& \makecell[c]{Randomized\\priors}
& \makecell[c]{Actor\\pessimism}
& \makecell[c]{Residual\\anchoring} \\
\midrule
\rowcolor{ablref!8}
\textcolor{ablref}{\textbf{\textit{RRL-AC}}}
& $\circ$ & $\circ$ & $\circ$ & $\circ$ & Adaptive \\
\midrule
V1 & $\circ$ & -- & $\circ$ & $\circ$ & Adaptive \\
\midrule
V2 & $\circ$ & $\circ$ & -- & $\circ$ & Adaptive \\
V3 & $\circ$ & $\circ$ & $\circ$ & -- & Adaptive \\
V4 & $\circ$ & $\circ$ & -- & -- & Adaptive \\
\midrule
V5 & $\circ$ & $\circ$ & $\circ$ & $\circ$ & $\beta=3$ \\
V6 & $\circ$ & $\circ$ & $\circ$ & $\circ$ & $\beta=1$ \\
\midrule
V7 & Q-boot. & $\circ$ & $\circ$ & $\circ$ & Adaptive \\
V8 & Q-boot. & -- & -- & -- & $\beta=3$ \\
\bottomrule
\end{tabular}

\begin{tablenotes}[flushleft]
\footnotesize
\item[] $\circ$: enabled; --: disabled; Q-boot.: Q-bootstrapping.
\item[] Boot.: bootstrapping; Critic reg.: conservative critic regularization.
\item[] Residual anchoring: adaptive or fixed coefficient $\beta$.
\end{tablenotes}
\end{threeparttable}
\vspace{-0.4cm}
\end{table}

\subsection{Ablation Settings}
\label{app:sim-ablation}

The eight variants (V1--V8) in
\mainfig{fig:ablation-comparison}{7} assess the individual
and combined effects of conservative critic regularization
(V1), prior-supported ensemble pessimism (V2--V4),
adaptive residual regularization (V5--V6), and in-sample
value bootstrapping (V7--V8).
Table~\ref{tab:ablation-settings} summarizes the component
configurations of each variant.
All variants use the simulation setup in Sec.~\ref{app:sim-setup}
and follow the final-policy evaluation protocol in
Sec.~\ref{app:sim-eval}.

\subsection{Collection-Scale Settings}
\label{app:sim-collection-scale}

We vary the number of asynchronous collectors (1, 2, 4,
and 8) on Fold Glasses while keeping the learning
setup and evaluation protocol (Secs.~\ref{app:sim-setup}
and~\ref{app:sim-eval}), GPU allocation for the learner
and drainer, and wall-clock budget fixed.

We also evaluate synchronous execution with eight
collectors.
The synchronous pipeline alternates between collecting
eight episodes and performing 1,000 learner iterations.
Residual weights are synchronized before each collection
block to ensure that all episodes are collected using
the latest policy.

Table~\ref{tab:collection-budget} reports the numbers of
admitted episodes and learner iterations within the
three-hour training budget.
The cumulative transition counts in the main paper
represent online transitions admitted to replay over
the same period.

\begin{table}[ht]
\centering\small
\caption{Admitted episodes and learner iterations
\\within the three-hour training budget.}
\label{tab:collection-budget}
\setlength{\tabcolsep}{5pt}
\begin{tabular}{@{}lrr@{}}
\toprule
Collectors & Admitted episodes & Learner iterations \\
\midrule
1 async & 411 & 364,931 \\
2 async & 845 & 351,538 \\
4 async & 1,717 & 343,835 \\
8 async & 3,842 & 302,008 \\
\midrule
8 sync & 862 & 107,000 \\
\bottomrule
\end{tabular}
\vspace{-0.4cm}
\end{table}

\subsection{Physical-Robot Protocol}
\label{app:real-protocol}

\noindent\textbf{Robot and observations.}
The robot in \mainfig{fig:real-world-overview}{1} comprises
two 7-DoF OpenArm manipulators and two 20-DoF Tesollo DG-5F-S hands.
A head-mounted ZED Mini provides stereo RGB observations
at $640\times360$ resolution and 30\,fps.
The policy receives the current left and right RGB frames,
each resized to $320\times192$, together with robot
proprioception.

\smallskip\noindent\textbf{Base policy.}
We fine-tune the RLDX-1.1-PT-IMG checkpoint~\cite{kim2026rldx1}
on 200 demonstration episodes for 40,000
optimizer steps using fused AdamW and a global batch
size of 128.
Training uses a learning rate of $10^{-4}$ with cosine
decay and 5\% warmup, a weight decay of $10^{-5}$,
and a gradient clipping threshold of 1.0.
The base-policy state and action representations each
comprise 60 coordinates, internally padded to 64 dimensions.
The action prediction horizon is 16, with the remaining
hyperparameters kept at their default values.

\smallskip\noindent\textbf{Cached feature representation.}
RLDX-1.1 produces VLM features $F(s)$ corresponding to
64 learnable cognition tokens, each with a feature
dimension of 4,096.
We apply the same mean-pooling and concatenation procedure
as in Sec.~\ref{app:sim-setup}, combining the 4,096-dimensional pooled
feature $z(s)$ with the 1,536-dimensional proprioceptive
feature $e(s)$ to obtain a 5,632-dimensional observation
representation $x(s)$.

\smallskip\noindent\textbf{Action representation and execution.}
The base-policy action comprises two absolute wrist poses
(3D position and 6D rotation representation per wrist),
40 absolute finger-joint targets, and two neck-joint targets.
The neck-joint targets remain unchanged and are excluded from residual learning, yielding
a per-step residual action dimension of $d=58$.

The base policy remains frozen during online learning.
The actor server returns the first 14 of the 16 predicted
action steps, including a four-step committed prefix for
real-time chunking.
The robot control process discards the prefix and enqueues
the remaining $H=10$ action steps for execution.
Residual corrections are applied only to these ten steps,
yielding a residual action-chunk dimension of $Hd=580$.
At a control frequency of 30\,Hz, the nominal policy-request
rate is 3\,Hz.

\smallskip\noindent\textbf{Computational resources.}
The learner and drainer use the same GPU allocation
as in the simulation setup (Sec.~\ref{app:sim-setup}).
The actor server and robot control processes run on a
local workstation equipped with an Intel Core Ultra 7
265K CPU, 128\,GB of RAM, and an NVIDIA GeForce RTX
5090 GPU.

\smallskip\noindent\textbf{Online adaptation setup.}
Residual learning focuses on the precision-critical
assembly stage, comprising strainer insertion and lid
placement.
We use the same online learning hyperparameters as in
the simulation experiments.
Over approximately 150 minutes of online adaptation,
200 episodes comprising 133,502 transitions are admitted
to replay, and the learner performs 154,816 iterations.

\smallskip\noindent\textbf{Evaluation protocol.}
Successful assembly requires strainer insertion, full lid
seating without tilt, and withdrawal of both hands.
Each method is evaluated over 30 trials.
Fig.~\ref{fig:real-initial-scenes} illustrates variations
in initial object configurations across trials.

\input{figures/figS2}

\section{Implementation Details}
\label{app:implementation}

This section describes the implementation of the
regularized residual learning algorithm and asynchronous
online learning pipeline presented in Secs.~III--V of
the main paper.

\subsection{Action Representation and Replay}
\label{app:replay}

\noindent\textbf{Action normalization.}
Executed actions are stored in the replay buffer in
unnormalized environment units and normalized without
clipping when sampled for training.
During training, sampled replay actions, cached BC proposals,
and residual corrections share a common normalized action
space defined by the per-coordinate action minima and
maxima of the demonstrations used for BC training.
Corrected policy actions are clipped to $[-1.1,1.1]$
before denormalization and execution.
Residual anchoring is applied to the post-clamp
displacement $\Delta_\psi$ defined in Eq.~(3) of the
main paper.

\smallskip\noindent\textbf{Chunk-level replay.}
Following prior chunk-based RL methods~\cite{li2025qchunking,xu2026rlt},
training samples are constructed from overlapping
windows of recorded trajectories starting at any control
step rather than only at policy decision boundaries.
Action chunks with fewer than $H$ valid steps are
padded with representation-specific no-op actions:
repeating the last valid target for absolute actions
and using zeros for delta actions.
Only the $K\leq H$ valid steps contribute to the
discounted chunk return and bootstrap multiplier
$\Gamma=b\gamma^K$.
The current and successor states are represented by
the cached VLA features $x=x(s)$ and $x'=x(s')$,
respectively.

\smallskip\noindent\textbf{Replay storage and batch sampling.}
The replay buffer combines initial demonstrations and
online experience, storing online transitions in a
frame-level ring buffer.
Following demonstration-only warmup, each training batch
is sampled with a fixed ratio of 70\% online experience
and 30\% initial demonstrations once online experience
becomes available.

\subsection{Distributional Value Learning}
\label{app:distributional-value}

\noindent\textbf{Distributional supervision.}
Following distributional implicit value learning~\cite{wang2026lwd},
the state-value network models the state-conditioned
distribution of replay-action Q-values. In our implementation,
we use $N_V=221$ uniformly spaced atoms over $[-0.05,1.05]$.
At each update, two critics are sampled uniformly
without replacement from the target Q ensemble.
The minimum of their Q-values at the recorded action
chunk is detached and clipped to the atom support.
The two-hot training target is constructed by assigning
linearly interpolated weights to the adjacent atoms.

\smallskip\noindent\textbf{Entropy-adaptive bootstrapping.}
To moderate optimistic bootstrapping under high
distributional entropy, we compute the normalized
entropy of the target value distribution~\cite{wang2026lwd}:
\begin{equation}
\mathcal{E}_V(x)
=
-\frac{
\sum_j p_{\bar{\phi}}(v_j\mid x)
\log p_{\bar{\phi}}(v_j\mid x)
}{
\log N_V
},
\label{eq:supp-value-entropy}
\end{equation}
where $\bar{\phi}$ denotes the target value-network
parameters.
The bootstrap quantile is determined as
\begin{equation}
\tau(x)
=
\operatorname{clip}
\left(
0.7-0.3\mathcal{E}_V(x),\,0.5,\,0.95
\right).
\label{eq:supp-value-quantile}
\end{equation}
Under this configuration, $\tau(x)\in[0.5,0.7]$,
shifting the bootstrap quantile toward the median
as entropy increases.
The bootstrap value is obtained as
\begin{equation}
V_{\mathrm{boot}}(x)
=
\operatorname{clip}
\left(
F^{-1}_{p_{\bar{\phi}}(\cdot\mid x)}(\tau(x)),
-0.05,1.05
\right),
\label{eq:supp-bootstrap-value}
\end{equation}
where the inverse CDF returns the first atom whose
cumulative probability reaches or exceeds $\tau(x)$.
Bootstrap-value clipping is redundant given the
current atom support.
No clipping is applied to the learned Q-values or
the full TD target.

\begin{table*}[t]
\centering\small
\begin{threeparttable}
\caption{Hyperparameters of the online learning methods.}
\label{tab:reference-config}
\definecolor{methodref}{HTML}{398879}
\setlength{\tabcolsep}{6pt}
\renewcommand{\arraystretch}{1.10}
\begin{tabular}{@{}lccccc@{}}
\toprule
Parameter
& \textcolor{methodref}{\textbf{\textit{RRL-AC}}}
& QC-FQL
& DSRL-NA
& RL Token
& EXPO-FT \\
\midrule

\multicolumn{6}{@{}l}{\textit{Network architecture}} \\
Actor hidden layers
& $3\times512$ & $4\times1024$ & $3\times512$
& $3\times512$ & $3\times512$ \\
Critic hidden layers
& $4\times512$ & $4\times512$ & $4\times512$
& $4\times512$ & $4\times512$ \\
Critic ensemble size $N_Q$
& 6 & 2 & 2 & 2 & 10 \\

\midrule
\multicolumn{6}{@{}l}{\textit{Optimization}} \\
Actor learning rate
& $10^{-5}$ & $3\times10^{-4}$ & $3\times10^{-4}$
& $10^{-4}$ & $3\times10^{-4}$ \\
Critic learning rate
& $10^{-4}$ & $3\times10^{-4}$ & $3\times10^{-4}$
& $10^{-4}$ & $3\times10^{-4}$ \\
Policy update delay
& 3 & 1 & 1 & 2 & 5 \\
Polyak update rate
& 0.005 & 0.005 & 0.005 & 0.005 & 0.005 \\

\midrule
\multicolumn{6}{@{}l}{\textit{Residual and critic regularization}} \\
Residual bound $c$
& 0.3 & -- & -- & -- & 0.2 \\
Conservative critic coefficient $\alpha$
& 0.005 & -- & -- & -- & -- \\
Conservative margin $m$
& 0.1 & -- & -- & -- & -- \\
Randomized prior scale $\lambda_{\mathrm{pr}}$
& 0.5 & -- & -- & -- & -- \\
Pessimism coefficient $\rho$
& 3 & -- & -- & -- & -- \\

\midrule
\multicolumn{6}{@{}l}{\textit{BC anchoring}} \\
Anchoring coefficient $\beta$ (initial if adaptive)
& 3 & -- & -- & 9.9 & -- \\
Coefficient bounds $[\beta_{\min},\beta_{\max}]$
& $[0.25,100]$ & -- & -- & -- & -- \\
Displacement budget $\epsilon$
& 0.01 & -- & -- & -- & -- \\
Displacement EMA rate $\kappa_D$
& 0.02 & -- & -- & -- & -- \\
Feedback cap multiplier $c_D$
& 5 & -- & -- & -- & -- \\
Feedback gain $\eta_u$
& $0.5$ & -- & -- & -- & -- \\

\midrule
\multicolumn{6}{@{}l}{\textit{Other method-specific hyperparameters}} \\
Distillation coefficient
& -- & 100 & -- & -- & -- \\
Flow integration steps
& -- & 10 & -- & -- & -- \\
Action-noise scale
& 0.005 & -- & -- & -- & -- \\
Latent noise scale
& -- & -- & 1.5 & -- & -- \\
Noise-aliasing fraction
& -- & -- & 0.5 & -- & -- \\
Initial entropy coefficient
& -- & -- & 0.001 & -- & 0.001 \\
Entropy-coefficient learning rate
& -- & -- & $3\times10^{-4}$ & -- & $3\times10^{-4}$ \\
Actor-update policy standard deviation
& -- & -- & -- & 0.03 & -- \\
Critic subset size
& 2 & -- & -- & 2 & 2 \\
Best-of-$N$ candidates
& 1 & 1 & 1 & 1 & 8 \\

\bottomrule
\end{tabular}

\begin{tablenotes}[flushleft]
\footnotesize
\item[] Hidden-layer configurations are specified as the number
of hidden layers $\times$ hidden width.

\item[] Policy update delay denotes the number of critic
updates per actor update.

\item[] -- indicates that a parameter is not applicable
or is not specified.

\item[] All methods use the AdamW optimizer and perform
15,000 demonstration-only critic warmup iterations.

\end{tablenotes}
\end{threeparttable}
\vspace{-0.4cm}
\end{table*}

\subsection{Network Architecture and Hyperparameters}
\label{app:hyperparameters}

Table~\ref{tab:reference-config} summarizes the network
architectures, optimization settings, and method-specific
hyperparameters for \textit{RRL-AC} and four baseline methods:
QC-FQL~\cite{li2025qchunking}, DSRL-NA~\cite{wagenmaker2025dsrl},
RL Token~\cite{xu2026rlt}, and EXPO-FT~\cite{dong2026expoft}.

\subsection{Online Learning Schedule}
\label{app:learning-schedule}

\noindent\textbf{Warmup and update schedule.}
Each learner iteration corresponds to one critic update.
During warmup, critics are trained solely on
demonstrations while the actor remains fixed.
For \textit{RRL-AC}, this includes both the Q- and
V-networks.
After warmup, actor updates follow the method-specific
delays in Table~\ref{tab:reference-config}.
In \textit{RRL-AC}, conservative critic regularization
and adaptive anchoring coefficient updates reuse
generated policy-actions and are therefore performed
only at actor update steps.

\smallskip\noindent\textbf{Exploration during collection.}
Each method uses its own exploration mechanism.
When additive action noise is used, it is held constant
across the $H$ steps of each chunk for temporal coherence.
\textit{RRL-AC} uses an action-noise scale of 0.005.

\smallskip\noindent\textbf{Asynchronous execution.}
Under asynchronous execution, the learner performs
updates without an update limit and
publishes updated policy weights every 500 learner
iterations.
Only trainable policy parameters are synchronized,
while frozen model components remain resident on
each actor server.

\section{Additional Learning Analysis}
\label{app:learning-analysis}

We complement the ablation studies and learning-dynamics
analyses in Sec.~VI-B of the main paper by examining
within-episode value progression, the relationship between
estimated Q-values and policy performance, and the
behavior of adaptive residual regularization.

\subsection{Within-Episode Value Progression}
\label{app:value-progression}

To examine how learned value functions reflect task
progression and episode outcomes, we evaluate the final
\textit{RRL-AC} policies and value functions over 90 diagnostic episodes per
task with collection-time exploration disabled.
Fig.~\ref{fig:qv-episode-traces} shows state values $V(s_t)$
and ensemble-mean action values $Q(s_t,A_t)$ evaluated
along the recorded trajectories.

Trajectories are aligned at the episode start and grouped
by outcome.
Mean trajectories are computed over 24-step bins,
retaining bins with contributions from at least three
episodes and at least 25\% of the corresponding outcome
group.

Successful episodes generally exhibit higher value estimates
toward task completion, with task-dependent separation
from unsuccessful episodes.
These observations suggest that the learned value functions
capture aspects of task progression and episode outcomes.
This analysis characterizes value estimates along realized
trajectories rather than the ability of the value functions
to rank alternative actions at a given state.

\input{figures/figS3}

\subsection{Value Estimates and Policy Performance}
\label{app:value-performance}

Fig.~\ref{fig:q-success-all-variants} examines the
relationship between Q-value estimates near the end of
training and final-policy success rates across the ablation
variants on Hanoi, Fold Glasses, and Microwave.
For each configuration, we compute the median of the
ensemble-mean Q-values logged for actor-proposed action
chunks on replay states over the final 20\% of learner
iterations.
Success rates are obtained from separate final-policy
evaluations following Sec.~\ref{app:sim-eval}.
Fig.~\ref{fig:q-time-full} shows the corresponding
Q-value trajectories throughout training, extending
the learning-dynamics analysis in Fig.~8 of the main paper.

The Q-bootstrap variants (V7--V8) exhibit higher estimated
Q-values but lower success rates than \textit{RRL-AC}
across all three tasks.
Variants with fixed BC anchoring (V5--V6) can also exhibit
substantial performance degradation at comparable or lower
Q-values.
These results indicate that higher estimated values alone
do not imply better policy performance, highlighting the
complementary roles of reliable value learning and residual
policy regularization in mitigating the exploitation of
unreliable Q-value estimates.
\input{figures/figS6}

\input{figures/figS4}
\input{figures/figS5}

\subsection{Adaptive Residual Regularization}
\label{app:adaptive-residual-regularization}

Fig.~\ref{fig:adaptive-anchoring} compares the training
dynamics of adaptive and fixed residual regularization.
Fixed regularization with $\beta=1$ allows excessive
deviation from BC, whereas $\beta=3$ progressively
suppresses residual corrections in Fold Glasses and
Microwave.
Adaptive regularization instead strengthens anchoring
when mean displacement exceeds the budget and relaxes
it when displacement falls below it.
This feedback mechanism mitigates excessive anchoring
while limiting policy deviation, preserving flexibility
for Q-guided policy improvement.

\smallskip\noindent\textbf{Mean and coordinate-wise corrections.}
The mean displacement budget regulates average displacement
rather than individual action coordinates.
Fig.~\ref{fig:residual-mean-max} illustrates this distinction
on Click Mouse: the minibatch-mean displacement remains
near $\epsilon=0.01$, while the largest individual corrections within each
minibatch approach the residual bound $c=0.3$.
Thus, a small mean displacement budget still permits
substantially larger corrections at specific action
coordinates and time steps.

\input{figures/figS7}

\newpage
\section{System Characterization}
\label{app:system}

This section provides measurement protocols and additional
quantitative results supporting the system efficiency
analysis in Sec.~V of the main paper.

\subsection{Hardware and Measurement Protocol}
\label{app:system-hardware}

System measurements use a learner with two NVIDIA H100
80-GB GPUs and a global batch size of 512.
For the computation-reuse benchmarks, we set the policy
update delay to 1, performing one actor update per critic
update to ensure that the measured throughput consistently
accounts for actor-side computation.
The learner host is equipped with two Intel Xeon 8480C
CPUs and 2\,TB of RAM, running PyTorch 2.7.0.

Learner throughput is measured in completed learner
iterations per second, accounting for replay access,
periodic diagnostics, checkpointing, and weight publication.
Each computation-reuse configuration is measured over
three runs with alternating configuration order and a
60-second warmup.
Waiting-time, collection-scaling, and synchronization
measurements follow the separate protocols described below.

\subsection{Asynchronous Execution and Experience Supply}
\label{app:system-scheduling}

\noindent\textbf{Synchronous learner waiting time.}
Waiting times in \mainfig{fig:system-characterization}{5(a)}
and Table~\ref{tab:system-measurements} are measured between
consecutive synchronous learner update blocks and decomposed
by stage using host timestamps.
Each block performs 125 learner iterations per admitted
episode.
Measurements cover 97 cycles with one collector and
33 cycles with eight collectors.
These waits include experience admission and host-side
preparation, rather than directly measuring GPU idle time.

\smallskip\noindent\textbf{Experience-supply scaling.}
We measure experience throughput with 1, 2, 4, and 8
asynchronous collectors.
Each configuration is measured twice for 600 seconds,
following settling periods of 270 and 120 seconds.
Table~\ref{tab:system-measurements} reports the averaged
episode completion and replay admission rates.

\subsection{Computation Reuse and Selective Data Access}
\label{app:system-cache}

To examine the effects of computation reuse and compact
replay representations on learner throughput,
Table~\ref{tab:learner-reuse-controls} compares replay
input configurations on the Microwave task.
The primary comparison disables prefetching across all
configurations.
Raw-image inputs comprise three $224\times224$ RGB views
per observation and use eight preprocessing workers per
learner rank.
Full-token inputs require pooling on the learner, with BC
proposals either recomputed by the frozen DiT or loaded
from cache.
Compact inputs directly load precomputed pooled features
and BC proposals.
To assess further gains from overlapping data preparation
and optimization, we additionally enable prefetching for
each cached-input configuration, where a worker prepares
the next replay batch while the learner optimizes the
current batch.

\smallskip\noindent\textbf{Measurement scope.}
Caching full tokens and BC proposals allows us to assess
data access and pooling overhead relative to compact inputs.
Cached features reside in host RAM on the learner node,
without remote storage access at each update.
The computation-reuse benchmarks measure learner throughput,
excluding cache construction, initial loading, and
preparation-worker resources.
These measurements characterize learner-side efficiency
rather than individual processing costs or overall
system efficiency.
Table~\ref{tab:replay-footprint} reports the corresponding
input, batch, and logical storage footprints.

\begin{table*}[t]
\centering\small
\begin{threeparttable}
\caption{Experience collection and weight-synchronization measurements.}
\label{tab:system-measurements}
\setlength{\tabcolsep}{6pt}
\renewcommand{\arraystretch}{1.10}
\begin{tabular}{@{}lll@{}}
\toprule
Metric & Configuration & Result \\
\midrule

\multicolumn{3}{@{}l}{
\textit{Asynchronous execution and experience supply}} \\

Mean learner waiting time
& 1 / 8 synchronous collectors
& 32.55 / 71.48\,s \\

Episode completion rate
& 1 / 2 / 4 / 8 asynchronous collectors
& 123 / 234 / 426 / 906 episodes/h \\

Replay admission rate
& 1 / 2 / 4 / 8 asynchronous collectors
& 94.9 / 182.1 / 376.6 / 743.1 kframes/h \\

\midrule
\multicolumn{3}{@{}l}{
\textit{Residual-only weight synchronization}} \\

Weight payload size
& Action head + residual / Residual only
& 2705.81 / 11.08 MiB \\

Mean synchronization latency
& Action head + residual / Residual only
& 16.38\,s / 77.3\,ms \\

Median synchronization latency
& Action head + residual / Residual only
& 15.85\,s / 58.7\,ms \\

95th-percentile synchronization latency
& Action head + residual / Residual only
& 22.30\,s / 191.0\,ms \\

\bottomrule
\end{tabular}

\begin{tablenotes}[flushleft]
\footnotesize
\item[] Waiting times are averaged across synchronous cycles.
Collection rates are averaged across two measurement runs.
\end{tablenotes}
\end{threeparttable}
\end{table*}

\begin{table*}[!tbp]
\centering\small
\begin{threeparttable}
\caption{Effects of computation reuse and replay prefetching
on learner throughput (policy delay = 1).}
\label{tab:learner-reuse-controls}
\setlength{\tabcolsep}{6pt}
\renewcommand{\arraystretch}{1.08}
\begin{tabular}{@{}lllrrr@{}}
\toprule
Learner input & BC proposals & Prefetch & Iterations/s
& Speedup & Peak GPU memory (GiB) \\
\midrule
Raw images & Recomputed & Off
& $0.262\pm0.005$ & $1.0\times$ & 30.75 \\
Full tokens & Recomputed & Off
& $0.883\pm0.012$ & $3.4\times$ & 11.61 \\
Full tokens & Cached & Off
& $1.297\pm0.027$ & $4.9\times$ & 9.97 \\
Pooled features & Cached & Off
& $22.790\pm0.907$ & $86.9\times$ & 7.49 \\
\midrule
Full tokens & Recomputed & On
& $1.207\pm0.223$ & $4.6\times$ & 11.61 \\
Full tokens & Cached & On
& $1.309\pm0.027$ & $5.0\times$ & 9.97 \\
Pooled features & Cached & On
& $26.770\pm0.142$ & $102.1\times$ & 7.49 \\
\bottomrule
\end{tabular}
\begin{tablenotes}[flushleft]
\footnotesize
\item[] Throughput is reported as mean $\pm$ sample standard
deviation over three runs.
Speedup is relative to raw-image inputs, using unrounded means.
GPU memory is the mean peak allocated memory on learner rank~0.
\end{tablenotes}
\end{threeparttable}
\end{table*}

\begin{table*}[t]
\centering\small
\begin{threeparttable}
\caption{Replay input and storage footprints on Microwave.}
\label{tab:replay-footprint}
\setlength{\tabcolsep}{6pt}
\renewcommand{\arraystretch}{1.10}
\begin{tabular}{@{}lllrrr@{}}
\toprule
Representation
& Shape per observation
& Data type
& Input size
& Batch footprint (MiB)
& Logical storage size \\
\midrule

RGB images
& $3\times224\times224\times3$
& uint8
& 441 KiB
& 445.4
& 30.88 GB \\

Full VLM tokens
& $247\times2048$
& FP16
& 988 KiB
& 999.9
& 69.06 GB \\

Mean-pooled VLM features
& $2048$
& FP16
& 4 KiB
& 15.9
& 279.61 MB \\

\bottomrule
\end{tabular}

\begin{tablenotes}[flushleft]
\footnotesize
\item[] Input sizes are per observation. Batch footprints cover
current and successor observations and other learner
fields (global batch size: 512).
\item[] Logical storage covers only the listed representations:
68,380 image records or 68,264 feature records, excluding other
replay fields. It does not represent compressed file size or
resident memory.
\item[] GB and MB use decimal units; MiB and KiB use binary units.
\end{tablenotes}
\end{threeparttable}
\end{table*}

\subsection{Residual-Only Weight Synchronization}
\label{app:system-sync}

To quantify weight-synchronization overhead, we measure
latency from learner-side weight export to receipt of actor
acknowledgment after decoding, parameter loading, and CUDA
synchronization.
The measurement includes the acknowledgment latency
from the actor back to the learner.

The comparison uses two actors running on L40S GPUs
on the same remote host with identical communication paths.
The reference configuration synchronizes both the BF16
VLA action head and the FP32 residual network, whereas
\textit{RRL-AC} synchronizes only the residual network.

For each configuration, we measure three alternating
blocks of 30 weight publications after three warmup
publications, yielding 180 latency measurements
across two actors.
Table~\ref{tab:system-measurements} reports payload sizes
and synchronization latencies.
Stage proportions in \mainfig{fig:system-characterization}{5(c)}
are computed by dividing each stage's mean latency by
the mean total latency.

\FloatBarrier
\bibliographystyle{IEEEtran}
\bibliography{references}

%% file: preamble.tex
\newif\ifseparatesupp
\separatesupptrue
\newif\ifdraft
\draftfalse
\newif\ifanonymous
\anonymousfalse
\newif\ifillustrative
\illustrativefalse
\ifillustrative\ifdraft\else
  \PackageError{ResidualRL}{Illustrative data requires draft mode}{Set illustrativefalse before disabling draft mode.}
\fi\fi
\usepackage[T1]{fontenc}
\usepackage{amsmath,amssymb}
\usepackage{graphicx,stfloats}
\usepackage{booktabs,tabularx,array}
\usepackage{algorithm,algorithmic}
\usepackage{xcolor,tikz,colortbl}
\usetikzlibrary{arrows.meta,positioning,fit,backgrounds}
\usepackage{cite}
\usepackage[hidelinks]{hyperref}
\usepackage[capitalise,noabbrev]{cleveref}
\newcommand{\paperauthors}{%
  \ifanonymous
    Anonymous Authors%
  \else
    \fontsize{10.5}{13}\selectfont
    Minsung~Yoon\textsuperscript{1,2},
    Yonghoon~Dong\textsuperscript{1,2},
    Seonil~Son\textsuperscript{2},
    Seongmin~Lee\textsuperscript{2},
    Jeongwon~Pyo\textsuperscript{2},
    Sung-Eui~Yoon\textsuperscript{1}\\[2pt]
    {\small\textsuperscript{1}\,KAIST\qquad\textsuperscript{2}\,RLWRLD}%
  \fi
}
\ifanonymous\else
  \IEEEaftertitletext{\vspace{-10pt}}
\fi

\newcommand{\E}{\mathbb{E}}
\newcommand{\sg}{\operatorname{sg}}
\newcommand{\clip}{\operatorname{clip}}
\newcolumntype{Y}{>{\raggedright\arraybackslash}X}
\newcommand{\appref}[2]{\ifseparatesupp Supplementary Material Sec.~#2\else Appendix~\ref{#1}\fi}

%% file: sections/01_introduction.tex
\section{Introduction}
\label{sec:introduction}
Vision-language-action (VLA) models have demonstrated strong capabilities in complex robotic manipulation~\cite{black2024pi0,kim2026rldx1,groot}, and action chunking further enables temporally coordinated behavior and mitigates compounding errors with non-Markovian expressivity and implicit ensembling~\cite{zhao2023act,lazzati2026does}.
However, behavioral cloning (BC) remains limited by the coverage and quality of training data. Reinforcement learning (RL) enables further policy refinement through reward feedback and repeated environmental interactions. Yet, fine-tuning large generative models incurs high computational costs~\cite{pirl,wang2026lwd}, limiting policy improvement within a constrained time budget.

Residual RL offers a computationally efficient alternative by freezing the pretrained policy and learning lightweight action corrections, retaining the base policy as a behavioral prior~\cite{yuan2025policydecorator,ankile2025resfit}. Chunk-level corrections preserve temporally coordinated actions and support coherent exploration and multi-step value learning~\cite{li2025qchunking}. 
However, optimizing an entire chunk introduces an $Hd$-dimensional action space, where $H$ denotes the chunk horizon and $d$ is the per-step action dimension. For example, our dual-arm Panda--Allegro setup produces 528-dimensional chunks ($12\times44$).
Limited interaction data provide sparse coverage of
this high-dimensional space, complicating value estimation
and sample-efficient adaptation~\cite{otto2025vlearn,luo2026exrl}.
Consequently, the residual actor may exploit overestimated
Q-values for poorly supported actions~\cite{fujimoto2018td3,fujimoto2019bcq},
potentially degrading pretrained policy performance~\cite{ma2026dawn}.
This motivates regularizing residual policy updates to
mitigate critic exploitation.

\input{figures/fig1}

Beyond algorithmic reliability, online adaptation under time constraints also depends on how quickly collected experience translates into policy improvements~\cite{wang2026lwd,guan2026rlvla3}. Asynchronous execution overlaps experience collection, data processing, policy optimization, and deployment, while dynamically participating environments increase data throughput and diversity. Algorithm design further influences system efficiency by determining which computations can be reused, what replay data must be transferred, and which parameters must be deployed. In particular, freezing the base policy and avoiding redundant base-policy inference reduce computational and communication overhead. These aspects motivate algorithm--system co-design for stable and efficient online policy improvement.

We introduce \textit{Regularized Residual Learning for Action Chunks (RRL-AC)}, an online RL framework combining algorithmic and system-level optimizations for stable and efficient policy improvement within a fixed wall-clock budget.
On the algorithmic side (Sec.~\ref{sec:method}), in-sample bootstrapping mitigates unreliable value propagation by eliminating next-policy-action queries~\cite{wang2026lwd}, while conservative critic regularization curbs Q-value overestimation for actions with limited data support~\cite{kumar2020cql}. Fixed randomized priors promote ensemble diversity for pessimistic policy optimization~\cite{osband2018randomizedprior}, while adaptive action-space regularization anchors residual corrections to the BC policy within a displacement budget.
On the system side (Sec.~\ref{sec:system}), an asynchronous pipeline overlaps experience collection, data preparation, optimization, and deployment across dynamically participating environments. Cached VLA features and action proposals avoid redundant computation, compact replay representations reduce memory and data transfer costs, and residual-only weight synchronization reduces deployment latency.

Across six DexJoCo~\cite{dexjoco} tasks, \textit{RRL-AC}
improves over pretrained BC with 264- and 528-dimensional
action chunks, showing more consistent gains than online
RL baselines under matched three-hour wall-clock budgets.
Ablations examine complementary roles of regularization
components, while horizon and collection-scale studies
assess chunk dimensionality and experience supply.
System profiling quantifies computational and communication
efficiency gains.
Finally, real-world experiments validate \textit{RRL-AC}
on bimanual kettle assembly with 580-dimensional action chunks.
Our contributions are:
\begin{enumerate}
\item A regularized chunk-level residual actor--critic
combining in-sample value bootstrapping, conservative
critic regularization, prior-supported ensemble pessimism,
and adaptive residual anchoring for reliable policy adaptation
in high-dimensional action-chunk spaces
(Sec.~\ref{sec:method}).

\item An asynchronous learning pipeline overlapping
collection, data preparation, and optimization, reusing
compact VLA caches, and synchronizing only residual
weights to reduce learning and deployment overhead
(Sec.~\ref{sec:system}).

\item Comprehensive evaluation showing fast, reliable online
policy improvement via algorithm--system co-design,
including ablation analyses, horizon and collection-scale
studies, system profiling, and physical-robot validation.
\end{enumerate}

%% file: figures/fig1.tex
\begin{figure}[!t]
  \centering
  \includegraphics[width=\columnwidth]{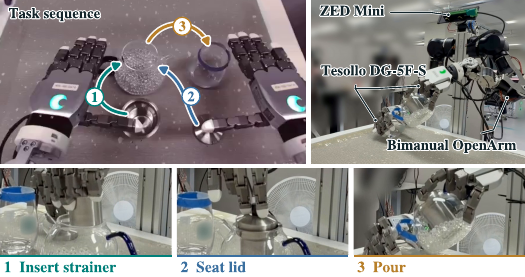}
  \vspace{-0.6cm}
\caption{\textbf{Real-world validation of \textit{RRL-AC} on a dexterous bimanual robot.}
The robot performs kettle assembly and pouring with high-dimensional action chunks. Experimental details and results are provided in Sec.~\ref{sec:real}.}
  \label{fig:real-world-overview}
\end{figure}

%% file: sections/02_related_work.tex
\section{Related Work}
\label{sec:related_work}

\subsection{Policy Adaptation and Value Learning}

RL-based post-training for VLAs ranges from direct policy
optimization to lightweight adaptation.
RECAP utilizes advantage-conditioned
supervision~\cite{amin2025recap}, while QAM variants optimize
generative policies via critic-guided adjoint
matching~\cite{li2026qam,dong2026trqam,dong2026sqam}.
Lightweight methods include DSRL, which adapts latent noise
in frozen diffusion policies~\cite{wagenmaker2025dsrl},
and RL Token, which learns a compact chunk actor anchored
to frozen VLA proposals~\cite{xu2026rlt}.
Residual methods instead correct base-policy actions:
Policy Decorator learns bounded chunk
corrections~\cite{yuan2025policydecorator}, while ResFiT
applies per-step corrections~\cite{ankile2025resfit}.
EXPO-FT combines residual editing with Q-guided
best-of-$N$ selection~\cite{dong2026expoft}.
These approaches balance adaptation cost and flexibility,
but unreliable Q-value guidance can degrade policy performance,
particularly in high-dimensional action spaces.

Chunk-based RL enables temporally coherent exploration
and multi-step value backups~\cite{li2025qchunking},
but makes reliable value estimation and policy optimization
challenging.
SEAR employs multi-horizon Q-value supervision over chunk
prefixes~\cite{nagy2026sear}, BORA uses per-step action-value
predictions~\cite{chen2026bora}, and Q-VGM improves critic
sensitivity to action chunks through layer-wise
conditioning~\cite{wang2026qvgm}.
ACPPO avoids action-chunk Q-functions by using only a
state-value critic~\cite{hahn2026acppo}, while DAWN improves
residual critic learning through base-policy warmup and
critic normalization~\cite{ma2026dawn}.
ExRL instead reduces the optimization space to discrete
execution-length decisions, bypassing high-dimensional
action optimization~\cite{luo2026exrl}.
For methods retaining direct action optimization,
however, improved critic learning alone may not prevent
actors from exploiting overestimated Q-values for
out-of-distribution (OOD) actions.

In-sample value learning mitigates unreliable value
propagation by avoiding bootstrapping through next-policy
actions~\cite{kostrikov2021iql}.
Complementary safeguards against critic exploitation
include conservative Q-value
regularization and calibration~\cite{kumar2020cql,nakamoto2024calqlcalibratedofflinerl},
pessimistic actor updates penalizing ensemble
disagreement~\cite{ghasemipour2022pessimisticestimatinguncertaintiesoffline},
and trust-region constraints on policy
deviation~\cite{dong2026trqam}.
Such safeguards become increasingly important as
action-space dimensionality grows, since sparse data
coverage leaves critic and actor learning 
vulnerable to value estimation errors.
To this end, \textit{RRL-AC} integrates regularization mechanisms
to mitigate the propagation and exploitation of unreliable
value estimates throughout residual actor--critic learning and empirically examines their complementary roles.

\subsection{Algorithm--System Co-Design for Online RL}

Online RL involves a continuous loop of experience collection,
data preparation, optimization, and deployment.
Synchronization bottlenecks can leave resources idle and delay
policy updates, particularly for computationally intensive
robot foundation models.
Distributed actor--learner architectures decouple collection
from training through shared
replay~\cite{wang2026lwd,horgan2018distributed},
while QT-Opt offloads Bellman target
computation~\cite{kalashnikov2018qtopt}.
RLinf and RL-VLA$^3$ further enhance resource utilization
through scheduling and fine-grained asynchronous
execution~\cite{yu2025rlinf,guan2026rlvla3}.

Beyond system design, online learning efficiency
also depends on algorithmic choices affecting computation reuse,
data transfer, and weight synchronization.
VLA-Precision accelerates LoRA-based action-expert fine-tuning
via frozen-context reuse, selective data access, and
LoRA weight synchronization~\cite{precision},
whereas RL Token and ResFiT reduce adaptation costs through
lightweight policies and cached features or
base actions~\cite{xu2026rlt,ankile2025resfit}.
Building on these advances, \textit{RRL-AC} decouples
VLA computation from actor--critic learning for
rapid yet reliable adaptation of high-dimensional
action chunks through lightweight, regularized optimization.
We integrate this design into an asynchronous pipeline
and assess system efficiency and the impact of collection
scale on policy improvement.

%% file: sections/03_problem.tex
\section{Problem Formulation and Background}
\label{sec:problem}

We consider efficient online adaptation of a pretrained VLA policy through
residual corrections to its action chunks under a fixed
wall-clock budget. Here, we define the decision
process, residual policy, replay transitions, and
fixed-budget evaluation as a foundation
for the subsequent description of our learning algorithm
(Sec.~\ref{sec:method}) and asynchronous infrastructure
(Sec.~\ref{sec:system}).

\subsection{Chunk-Level Decision Process}
\label{sec:process}

We formulate the task as a Markov decision process (MDP)
$\mathcal M=(\mathcal S,\mathcal A,p,r,\rho_0,\gamma)$, where
$\mathcal S$ is the state space,
$\mathcal A$ the action space,
$p(s_{t+1}\mid s_t,a_t)$ the transition dynamics,
$r(s_t,a_t)$ the reward function,
$\rho_0$ the initial-state distribution, and
$\gamma\in(0,1)$ the discount factor.
We consider the observation context $s_t$, comprising
task instructions, robot proprioception, and camera images,
as the state.
The objective is to maximize the expected discounted return by optimizing the policy $\pi$:
\begin{equation}
J(\pi)=\E_{s_0\sim\rho_0,\,\pi,\,p}
\Bigl[\textstyle\sum_{t\ge0}\gamma^t r(s_t,a_t)\Bigr].
\label{eq:return}
\end{equation}

For joint optimization of temporally coordinated
actions, we formulate the decision process at the chunk level.
Unlike a step-wise policy $\pi(a_t\mid s_t)$, a chunk policy
$\pi(A_t\mid s_t)$ generates an \emph{action chunk}
$A_t=[a_t,\dots,a_{t+H-1}]^\top\in\mathcal A^H$
at decision steps $t\in\{0,H,2H,\dots\}$.
The actions within the chunk are executed without replanning over the
\emph{execution horizon} $H$.
Treating each chunk as a temporally extended action induces
a chunk-level MDP
$\mathcal M_H=(\mathcal S,\mathcal A^H,p_H,r_H,\rho_0,\gamma^H)$~\cite{li2025qchunking},
where $p_H(s_{t+H}\mid s_t,A_t)$ denotes the chunk-level
transition dynamics and $r_H$ the expected discounted
chunk reward:
\begin{equation}
r_H(s_t,A_t)=\E[R_t\mid s_t,A_t],
\:\,
R_t=\sum_{j=0}^{H-1}\gamma^j r(s_{t+j},a_{t+j}).
\label{eq:chunk_reward}
\end{equation}
Early termination is modeled by an absorbing terminal state
with zero subsequent rewards, preserving the discounted
return in Eq.~\eqref{eq:return} while shifting decisions
to the chunk level.

\subsection{Residual Policy}
\label{sec:residual}

\input{figures/fig2}

\textit{RRL-AC} trains a lightweight residual network while
keeping the base VLA frozen. We consider VLA architectures
with a diffusion transformer action head conditioned on
features from a separate VLM backbone, as in
GR00T~\cite{groot} and RLDX~\cite{kim2026rldx1}.
As shown in Fig.~\ref{fig:model-interface}, the action
head takes VLM tokens $F(s)$ and an encoded proprioceptive
token $e(s)$ to generate a base chunk proposal
$\bar A\sim\pi_{\rm BC}(\cdot\mid s)$, comprising the $H$ action steps selected for execution.
To refine the base proposal, the residual network $f_\psi$
takes the flattened action chunk $\bar A$ and a compact
observation representation $x(s)=[z(s);e(s)]$, where
$z(s)=\operatorname{mean}_{\rm tokens}F(s)$,
and predicts a bounded correction $\delta_\psi$ to produce
the corrected action chunk $A_\psi$ as follows:
\begin{equation}
\begin{aligned}
\delta_\psi(s,\bar A)
&=M\odot c\tanh f_\psi(x(s),\bar A),\\
A_\psi(s,\bar A)
&=\mathcal C\bigl(\bar A+\delta_\psi(s,\bar A)\bigr),\\
\Delta_\psi(s,\bar A)
&=A_\psi(s,\bar A)-\bar A.
\end{aligned}
\label{eq:residual}
\end{equation}
$M\in\{0,1\}^{H\times d}$ selects action entries
to be corrected, $c>0$ bounds the correction magnitude,
and $\mathcal C$ enforces action limits.
The resulting policy $\pi_\psi$ samples a base proposal
and applies the learned residual correction to produce
$A_\psi$.
All three action quantities $\bar A$, $\delta_\psi$,
and $A_\psi$ share a normalized action space defined
by the BC demonstration statistics.
Before execution, $A_\psi$ is denormalized to its original
action space.
Executed actions are stored unnormalized in the replay
buffer and normalized when sampled for training.
The post-clamp displacement $\Delta_\psi$ is used for
residual displacement regularization in Sec.~\ref{sec:anchor}.

The action-value networks $Q_i(x,A)$ estimate the value
of action chunks conditioned on the shared observation
representation $x=x(s)$, while the state-value network
$V(x)$ estimates the value of $x$ without conditioning
on actions.

\subsection{Replay Transitions}
\label{sec:replay}

We maintain a replay buffer
$\mathcal D=\mathcal D_0 \cup \mathcal D_{\rm on}$,
combining initial demonstration trajectories $\mathcal D_0$
with collected online experience $\mathcal D_{\rm on}$. For chunk-based RL, we
construct replay samples from recorded trajectories
starting at time step $t$:
\begin{equation}
\tau_t=(s_t,A_{\mathcal D,t},R_t,s'_t,\Gamma_t).
\label{eq:chunkreward}
\end{equation}
Here, $A_{\mathcal D,t}\in\mathcal A^H$ is a length-$H$
recorded action chunk, padded with representation-specific
no-op actions if the episode ends within the window.
With $K_t\leq H$ denoting the number of valid steps,
the discounted return and bootstrap multiplier are
\begin{equation}
R_t=\sum_{j=0}^{K_t-1}\gamma^j r_{t+j},
\quad
\Gamma_t=b_t\gamma^{K_t},
\label{eq:replayreturn}
\end{equation}
where $r_t=r(s_t,a_t)$ and $b_t=0$ upon task termination
and $1$ otherwise.
Samples with $b_t=1$ bootstrap from $s'_t=s_{t+K_t}$.

Following prior chunk-based RL methods~\cite{xu2026rlt,li2025qchunking},
we improve data utilization by sampling overlapping
action chunks, rather than restricting samples to policy decision boundaries.

For each replay context, we cache the frozen VLA
representation $x(s)$ and BC proposal $\bar A$.
The recorded chunks $A_{\mathcal D}$ are used for critic
learning, while cached proposals condition the residual
policy and serve as references for BC regularization, as described in Sec.~\ref{sec:method}.
Hereafter, $\mathbb E_{\mathcal D}$ denotes expectation
over replay samples and their associated cached proposals.

\subsection{Objective Under a Wall-Clock Budget}
\label{sec:budget}

We focus on policy improvement within a fixed wall-clock
budget $B$ rather than on sample efficiency alone. 
Let $u$ index learner iterations, with
$\psi^{(u)}$ denoting the residual parameters after
iteration $u$ and $t_u$ the elapsed wall-clock time.
We select a final checkpoint for evaluation as
\begin{equation}
\psi_B=\psi^{(u_B)},\quad
u_B=\max\{u:t_u\leq B\},
\label{eq:returned}
\end{equation}
where $u=0$ denotes the initial policy with $t_0=0$.

We evaluate the final policy $\pi_{\psi_B}$ by its task
success probability under an evaluation initial-state
distribution $\rho_0^{\rm eval}$:
\begin{equation}
S_B=S(\psi_B),\quad
S(\psi)=\Pr_{\rho_0^{\rm eval},p,\pi_\psi}
[\mathrm{success}].
\label{eq:objective}
\end{equation}
We aim to maximize $S_B$, using discounted
return $J(\pi_\psi)$ as a surrogate objective.
To this end, we combine regularized residual learning
for rapid, reliable updates in Sec.~\ref{sec:method}
with an asynchronous system for efficient online
learning in Sec.~\ref{sec:system}.

%% file: figures/fig2.tex
\begin{figure}[!t]
  \centering
  \includegraphics[width=0.97\columnwidth]{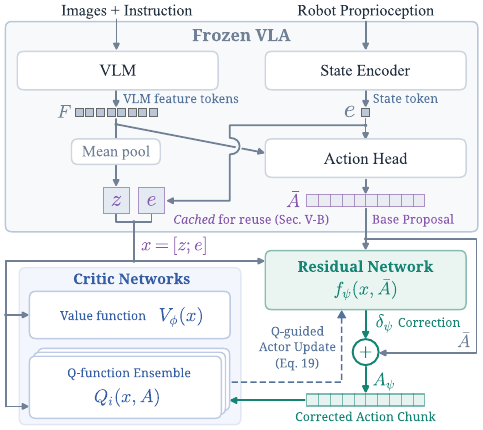}
  \vspace{-0.25cm}
\caption{\textbf{Chunk-level residual actor--critic architecture.}
The frozen VLA generates a base action chunk $\bar A$
from full VLM tokens $F$ and encoded state $e$.
The residual network $f_\psi$ takes $x=[z;e]$, with
$z$ obtained by mean-pooling $F$, and $\bar A$
to predict a masked, bounded correction $\delta_\psi$.
The highlighted $x$ and $\bar A$ are cached and reused
during learning (Sec.~\ref{sec:reuse}).
The correction is added to $\bar A$ and clipped in
normalized action space, yielding $A_\psi$ for
denormalization and execution.
The Q-networks estimate action values from $x$ and $A$,
while the V-network estimates state values from $x$ alone.
The dashed arrow denotes the action gradient from the
Q-function ensemble for residual optimization.}
\label{fig:model-interface}
\end{figure}

%% file: sections/03_method.tex
\input{figures/fig3}
\section{Regularized Residual Learning\\ for Action Chunks (\textit{RRL-AC})}
\label{sec:method}

Reliable residual learning in high-dimensional action-chunk
spaces requires mitigating value estimation errors and
limiting their exploitation during policy optimization.
We first restrict unreliable value propagation through
in-sample bootstrapping (Sec.~\ref{sec:4-A}).
Since this alone does not prevent Q-value overestimation
for current-policy actions with limited data support,
we regularize critic fitting (Sec.~\ref{sec:4-B}).
To discourage policy updates toward uncertain regions,
we employ prior-supported ensemble pessimism (Sec.~\ref{sec:4-C})
and further regulate deviation from the base BC policy through
adaptive residual anchoring (Sec.~\ref{sec:4-D}).
We examine their complementary roles through ablation studies
and learning-dynamics analyses in Sec.~\ref{sec:6-B}.

\subsection{In-Sample Value Bootstrapping}
\label{sec:iql}
\label{sec:4-A}

In-sample value bootstrapping approaches mitigate unreliable
value propagation by constructing critic targets without
querying next-policy actions.
Let $Q_i(x,A)$ denote the $i$th scalar critic,
$Q_i^-$ its Polyak-averaged target, and $N_Q\geq2$
the ensemble size. For a replay sample in
Eq.~\eqref{eq:chunkreward}, let $x'=x(s')$.
Following in-sample value
learning~\cite{kostrikov2021iql,wang2026lwd}, we define
\begin{align}
y_V &= R+\Gamma\,\sg[V_{\rm boot}(x')],\\
L_{\rm TD}
&=\E_{\mathcal D}\frac1{N_Q}\sum_{i=1}^{N_Q}
\bigl(Q_i(x,A_{\mathcal D})-y_V\bigr)^2,
\label{eq:iql}
\end{align}
where $\sg$ denotes the stop-gradient operation,
$V_{\rm boot}(x')$ the bootstrap value,
and $y_V$ the TD target for Q-functions.
To estimate $V_{\rm boot}$, we adopt distributional
implicit value learning~\cite{wang2026lwd}.
The state-value network predicts a categorical distribution
$p_\phi(v_j\mid x)$ over $N_V$ value atoms
and is trained against a two-hot encoding of the detached
recorded-action Q estimate:
\begin{equation}
L_V=-\E_{\mathcal D}\sum_{j=1}^{N_V}
w_j(q^-_{\rm data})\log p_\phi(v_j\mid x).
\label{eq:valueloss}
\end{equation}
Here, $q^-_{\rm data}$ is the minimum Q-value across
randomly sampled target critics at $(x,A_{\mathcal D})$,
mitigating overestimation while limiting excessive pessimism.
The weights $w_j$ linearly interpolate its support-clipped
value between adjacent atoms.
We obtain $V_{\rm boot}$ from the target value distribution
via an entropy-adaptive quantile, as detailed in
Supplementary Material Sec.~S2-B.

While in-sample bootstrapping restricts value propagation
to data-supported actions, it still leaves Q-values at
poorly supported policy actions vulnerable to overestimation.

\begin{algorithm}[t]
\centering
\begin{minipage}{0.98\columnwidth}
\caption{\textit{RRL-AC} Training Iteration}
\label{alg:rrlac}
\small
\begin{algorithmic}[1]
\setlength{\itemsep}{2.5pt}
\REQUIRE Replay $\mathcal D$, critics and their targets,
actor $\psi$, regularization state $(\bar D_u,\beta_u)$,
iteration $u$, warmup $u_{\rm warm}$, policy delay $d_\pi$

\STATE Sample replay batch and cached BC proposals
\STATE Update value network $V_\phi$ using $L_V$
{\scriptsize$\;\triangleright$ Eq.~\eqref{eq:valueloss}}
\STATE Form TD target $y_V$ and set $L_Q\gets L_{\rm TD}$
{\scriptsize$\;\triangleright$ Eq.~\eqref{eq:iql}}
\STATE $b_u\gets (u\geq u_{\rm warm})\land
((u-u_{\rm warm})\bmod d_\pi=0)$
\IF{$b_u$}
    \STATE Generate corrected action chunks $A_\psi$
    {\scriptsize$\;\triangleright$ Eq.~\eqref{eq:residual}}
    \STATE Add $L_{\rm cons}$ using $\sg[A_\psi]$ to $L_Q$
    {\scriptsize$\;\triangleright$ Eq.~\eqref{eq:cql1}}
    \STATE Form actor loss $L_\pi$ and displacement $D_{{\rm batch},u}$
    {\scriptsize$\;\triangleright$ Eq.~\eqref{eq:actor}}
\ENDIF
\STATE Update Q-networks $\{Q_i\}$ using $L_Q$
\IF{$b_u$}
    \STATE Update residual actor $\psi$ using $L_\pi$
    \STATE Update regularization state $(\bar D_{u+1},\beta_{u+1})$
    {\scriptsize$\;\triangleright$ Eqs.~\eqref{eq:dual1}--\eqref{eq:dual2}}
\ENDIF
\STATE Polyak-update Q- and V-network targets
\end{algorithmic}
\end{minipage}
\end{algorithm}

\subsection{Policy-Action Critic Regularization}
\label{sec:cons}
\label{sec:4-B}

Temporal-difference (TD) learning fits Q-values at
recorded actions $A_{\mathcal D}$ but provides limited
supervision for current-policy actions $A_\psi$ in
regions with sparse data coverage, leaving their
Q-values vulnerable to overestimation.
Inspired by policy-action value
regularization~\cite{dong2026sqam}, we employ
a margin-based penalty to encourage conservative
Q-value estimates at policy actions relative to
recorded actions, as illustrated in
Fig.~\ref{fig:regularized-online-overview}(a).
With $\widehat A_\psi=\sg[A_\psi(s,\bar A)]$,
we define
\begin{align}
L_{\rm cons}
&=\alpha\E_{\mathcal D}
\frac{1}{N_Q}\sum_{i=1}^{N_Q}
\Bigl[Q_i(x,\widehat A_\psi)\nonumber\\
&\hspace{26mm}
-Q_i(x,A_{\mathcal D})+m\Bigr]_+,
\label{eq:cql1}\\
L_Q&=L_{\rm TD}+L_{\rm cons}.
\label{eq:cql2}
\end{align}
Here, $[z]_+=\max(z,0)$, $\alpha\geq0$ controls
the regularization strength, and $m\geq0$ specifies
the conservative margin.
The hinge formulation limits excessive pessimism
by imposing no further penalty once the margin
is satisfied, while TD learning anchors
recorded-action Q-values to their TD targets.

For computational efficiency, we apply $L_{\rm cons}$
only at delayed actor updates, reusing the residual
actions generated for actor optimization.
Intervening critic updates use $L_{\rm TD}$ alone.

\subsection{Randomized Priors for Ensemble Pessimism}
\label{sec:prior}
\label{sec:4-C}

Conservative critic regularization acts as a corrective
mechanism, suppressing potentially overestimated Q-values
at policy actions to guide the policy back toward
data-supported regions.
However, sparse data coverage in high-dimensional action-chunk spaces may still leave policy updates vulnerable to
unreliable Q-value guidance.
To discourage updates toward poorly supported regions
in the first place, we employ ensemble pessimism,
favoring directions that increase mean Q-values while
penalizing increases in ensemble disagreement.

The effectiveness of this approach depends on informative
disagreement across critics.
Yet critics trained on shared data may develop similar
Q-value estimates, limiting their ability to express
uncertainty beyond the data distribution~\cite{an2021edac}.
To maintain ensemble diversity, we augment each critic
with an independently initialized, fixed randomized
prior~\cite{osband2018randomizedprior}:
\begin{equation}
Q_i(x,A)=f_{\theta_i}(x,A)+\lambda_{\rm pr}p_i(x,A).
\label{eq:prior}
\end{equation}
Here, $f_{\theta_i}$ is the learnable network,
$p_i$ is the frozen prior, and $\lambda_{\rm pr}\geq0$
controls the prior contribution.
Target critics retain the same priors with
Polyak-averaged learned components.
The resulting ensemble diversity is also leveraged for
pessimistic value estimation through the subset
minimum in Sec.~\ref{sec:4-A}.

Based on this randomized-prior Q ensemble, we optimize
the residual actor using a pessimistic actor score
$Q_{\rm act}$:
\begin{align}
Q_{\rm act}(x,A)
&=\mu_Q(x,A)-\rho\sigma_Q(x,A),
\quad\rho\geq0,\\
\mu_Q(x,A)
&=\frac1{N_Q}\sum_{i=1}^{N_Q}Q_i^-(x,A),\\
\sigma_Q(x,A)
&=\sqrt{\frac1{N_Q-1}\sum_{i=1}^{N_Q}
\bigl(Q_i^-(x,A)-\mu_Q(x,A)\bigr)^2}.
\label{eq:score}
\end{align}
The resulting action gradient,
$\nabla_AQ_{\rm act}=\nabla_A\mu_Q-\rho\nabla_A\sigma_Q$,
balances mean-value ascent against increasing ensemble 
disagreement, as depicted in
Fig.~\ref{fig:regularized-online-overview}(b).
During actor optimization, gradients propagate through
both learned and prior components to the corrected
action chunk $A_\psi$.
The coefficient $\rho$ controls the trade-off between
value maximization and disagreement penalization.
Sec.~\ref{sec:res-mech} evaluates the individual and
combined effects of randomized priors and pessimism.

\subsection{Adaptive Residual Regularization}
\label{sec:anchor}
\label{sec:4-D}

While ensemble pessimism discourages updates toward
uncertain regions, it does not directly regulate
deviation from the base BC policy.
Beyond the per-coordinate bounds on residual corrections,
we employ adaptive regularization to control mean
displacement during policy optimization.
Using the post-clamp displacement $\Delta_\psi=A_\psi-\bar A$
from Eq.~\eqref{eq:residual}, we define
\begin{gather}
d_{\rm BC}(A_\psi,\bar A)
=\frac1H\sum_{h=1}^{H}
\sqrt{\frac1d\sum_{j=1}^{d}
\Delta_{\psi,hj}^{\,2}},\\
D(\psi)=\E_{\mathcal D}
[d_{\rm BC}(A_\psi,\bar A)].
\label{eq:distance}
\end{gather}
The distance measures the mean per-step RMS displacement
from the paired BC proposal in normalized action units.

At actor update steps $u$, we minimize an objective
combining pessimistic value maximization and residual anchoring:
\begin{equation}
L_\pi(\psi)=
\underbrace{-\E_{\mathcal D}
[Q_{\rm act}(x,A_\psi)]}_{\text{pessimistic value maximization}}
+\underbrace{\beta_uD(\psi)}_{\text{residual anchoring}}.
\label{eq:actor}
\end{equation}
The effect of residual anchoring varies with the evolving
scale of Q-values and their gradients, making it difficult
to select an appropriate coefficient in advance.
Weak regularization allows excessive deviation,
whereas strong regularization suppresses
beneficial residual corrections.
Rather than fixing $\beta_u$, we adapt the principle of
adaptive trust-region regularization~\cite{dong2026trqam}
to the action space.
Specifically, we set a mean displacement budget $\epsilon$
and adjust $\beta_u$ to promptly bring excessive
displacement back within the budget and relax anchoring
to facilitate value maximization when
displacement falls below it.
As illustrated in Fig.~\ref{fig:regularized-online-overview}(c),
the coefficient update is based on an exponential moving
average (EMA) of minibatch displacement $D_{{\rm batch},u}$,
with the feedback input capped:
\begin{align}
\bar D_{u+1}
&=(1-\kappa_D)\bar D_u
+\kappa_D\min(D_{{\rm batch},u},c_D\epsilon),
\label{eq:dual1}\\
\beta_{u+1}
&=\clip \bigl(
\beta_u+\eta_u(\bar D_{u+1}-\epsilon),
\beta_{\min},\beta_{\max}
\bigr).
\label{eq:dual2}
\end{align}
Here, $0<\kappa_D\leq1$ is the EMA rate,
$c_D>1$ caps the feedback input, and
$\eta_u\geq0$ controls the feedback gain.
Anchoring is strengthened when $\bar D_{u+1}>\epsilon$
and relaxed when $\bar D_{u+1}<\epsilon$,
subject to $0\leq\beta_{\min}\leq\beta_{\max}$.
The input cap limits the influence of large displacements
on feedback, while the actor loss uses uncapped displacement.
Applying the budget to mean displacement rather than
individual coordinates limits excessive deviation from
the base policy while allowing larger corrections at
specific time steps or along particular action coordinates
when beneficial for action-value maximization.
Sec.~\ref{sec:res-mech} and Supplementary Material
Sec.~S3-C compare the learning dynamics of adaptive
and fixed regularization.

Algorithm~\ref{alg:rrlac} summarizes the learning procedure,
with actor optimization, conservative critic regularization,
and adaptive coefficient updates sharing a delayed schedule
after warmup.

\input{figures/fig4}

%% file: figures/fig3.tex
\begin{figure*}[!t]
  \centering
  \includegraphics[width=0.98\textwidth]{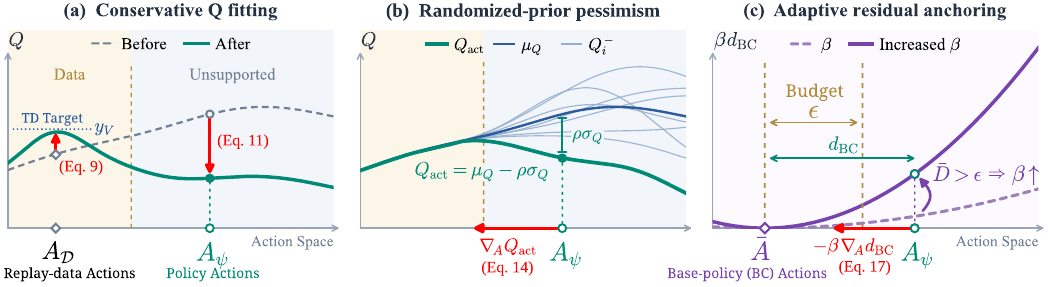}
  \vspace{-0.3cm}
\caption{
\textbf{Complementary regularization mechanisms.}
\textbf{(a)} In-sample bootstrapping and conservative critic
regularization (Secs.~\ref{sec:4-A} and \ref{sec:4-B}):
TD learning fits replay-action Q-values to the in-sample
target $y_V$, while a margin penalty suppresses
excessive policy-action Q-values.
\textbf{(b)} Prior-supported ensemble pessimism
(Sec.~\ref{sec:4-C}):
fixed randomized priors maintain critic diversity,
while pessimistic actor updates penalize ensemble disagreement.
\textbf{(c)} Adaptive regularization
(Sec.~\ref{sec:4-D}):
residual anchoring penalizes displacement from $\bar A$,
while feedback adjusts $\beta$ to keep
mean displacement $\bar D$ within the budget $\epsilon$.
}
  \label{fig:regularized-online-overview}
  \vspace{-0.2cm}
\end{figure*}

%% file: figures/fig4.tex
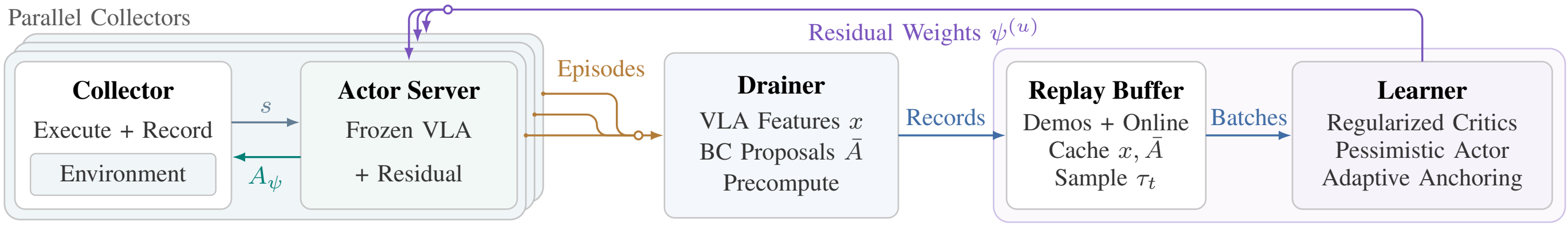
\begin{figure*}[t]
\centering
\begin{tikzpicture}[>=Latex,font=\fontsize{8}{10}\selectfont,
 card/.style={draw=black!22,line width=.5pt,rounded corners=1.2mm,
   fill=white,minimum height=17mm,inner sep=1.5mm},
 route/.style={rounded corners=1.2mm,line cap=round,line join=round},
 flow/.style={route,-{Latex[length=1.5mm,width=1.1mm]},draw=black!58,line width=.65pt},
 lab/.style={font=\fontsize{8}{10}\selectfont,text=black!65,inner sep=1pt},
 title/.style={font=\fontsize{8.5}{10}\selectfont\bfseries,text height=6.5pt,text depth=1.5pt},
 body/.style={align=center,text=black!80,text height=6pt,text depth=1.5pt}]
\definecolor{collection}{HTML}{F0F5F8}
\definecolor{inference}{HTML}{F2F8F6}
\definecolor{encoding}{HTML}{F4F7FB}
\definecolor{learning}{HTML}{F6F3FA}
\definecolor{feedback}{HTML}{7953BD}
\definecolor{observations}{HTML}{647E93}
\definecolor{actions}{HTML}{007F76}
\definecolor{episodes}{HTML}{B37C39}
\definecolor{prepared}{HTML}{416DA5}
\foreach \offset in {.20,.10,0}{
  \draw[rounded corners=1.8mm,fill=collection,draw=black!23,line width=.5pt]
    ({-.12+\offset},{-.97+\offset}) rectangle ({5.9+\offset},{.97+\offset});
}
\node[lab,anchor=west] at (-.12,1.36) {Parallel Collectors};
\node[card,minimum width=25mm] (collector) at (1.25,0) {};
\node[title] at (1.25,.51) {Collector};
\node[body] at (1.25,.05) {Execute + Record};
\draw[fill=collection,draw=black!25,rounded corners=.6mm]
  (.18,-.69) rectangle (2.32,-.21);
\node[body] at (1.25,-.45) {Environment};

\node[card,minimum width=25mm,fill=inference] (actor) at (4.55,0) {};
\node[title] at (4.55,.51) {Actor Server};
\node[body] at (4.55,.05) {Frozen VLA};
\node[body] at (4.55,-.45) {+ Residual};

\node[card,minimum width=27mm,minimum height=19mm,fill=encoding] (drainer) at (8.85,0) {};
\node[title] at (8.85,.57) {Drainer};
\node[body] at (8.85,.16) {VLA Features $x$};
\node[body] at (8.85,-.20) {BC Proposals $\bar A$};
\node[body] at (8.85,-.56) {Precompute};

\draw[rounded corners=1.8mm,fill=learning!50,draw=feedback!35,line width=.5pt]
  (11.30,-1.00) rectangle (17.90,1.00);

\node[card,minimum width=23mm] (replay) at (12.6,0) {};
\node[title] at (12.6,.51) {Replay Buffer};
\node[body] at (12.6,.14) {Demos + Online};
\node[body] at (12.6,-.18) {Cache $x,\bar A$};
\node[body] at (12.6,-.50) {Sample $\tau_t$};

\node[card,minimum width=30mm,fill=learning] (learn) at (16.25,0) {};
\node[title] at (16.25,.51) {Learner};
\node[body] at (16.25,.14) {Regularized Critics};
\node[body] at (16.25,-.18) {Pessimistic Actor};
\node[body] at (16.25,-.50) {Adaptive Anchoring};

\draw[flow,draw=observations] ([yshift=1.5mm]collector.east)--([yshift=1.5mm]actor.west)
  node[lab,text=observations,midway,above=2pt] {$s$};
\draw[flow,draw=actions] ([yshift=-2.5mm]actor.west)--([yshift=-2.5mm]collector.east)
  node[lab,text=actions,midway,below=2pt] {$A_\psi$};
\coordinate (episodejoin) at (7.20,0);
\draw[route,draw=episodes,line width=.65pt] (5.9,0)--(episodejoin);
\draw[route,draw=episodes,line width=.65pt] (6.00,.24)
  --(6.72,.24)--(6.72,0)--(episodejoin);
\draw[route,draw=episodes,line width=.65pt] (6.10,.48)
  --(6.95,.48)--(6.95,0)--(episodejoin);
\draw[flow,draw=episodes] (episodejoin)--(drainer.west);
\draw[draw=episodes,fill=white,line width=.65pt] (episodejoin) circle (1.3pt);
\foreach \x/\y in {5.9/0,6.00/.24,6.10/.48}{
  \fill[episodes] (\x,\y) circle (.7pt);
}
\node[lab,text=episodes,anchor=south] at (6.77,.58) {Episodes};
\draw[flow,draw=prepared] (drainer.east)--(replay.west);
\node[lab,text=prepared,anchor=south] at (10.75,.07) {Records};
\draw[flow,draw=prepared] (replay.east)--(learn.west) node[lab,text=prepared,midway,above=2pt] {Batches};
\coordinate (weightjoin) at (5.00,1.45);
\draw[route,draw=feedback,line width=.65pt] (learn.north)--(16.25,1.45)--(weightjoin);
\draw[flow,draw=feedback] (weightjoin)-|(actor.north);
\draw[flow,draw=feedback] (weightjoin)-|(4.65,1.07);
\draw[flow,draw=feedback] (weightjoin)-|(4.75,1.17);
\draw[draw=feedback,fill=white,line width=.65pt] (weightjoin) circle (1.3pt);
\node[lab,text=feedback,anchor=north] at (10.5,1.40)
  {Residual Weights $\psi^{(u)}$};
\end{tikzpicture}\par
\vspace{-0.1cm}
\caption{\textbf{Asynchronous online learning pipeline.}
Parallel actor--collector replicas execute residual-corrected
action chunks $A_\psi$ conditioned on observation contexts $s$
and send completed episodes to a shared drainer.
The drainer precomputes compact VLA representations
$x$ and BC proposals $\bar A$.
The replay buffer caches these outputs, combines
demonstration and online records, and supplies
chunk-level transitions $\tau_t$ for training.
Collection, preparation, optimization, and deployment proceed
asynchronously, with the learner periodically publishing
only residual weights $\psi^{(u)}$ to the actors.}
\label{fig:architecture}
\vspace{-0.1cm}
\end{figure*}

%% file: sections/04_system.tex
\section{Asynchronous Online Learning System}
\label{sec:system}

Online policy improvement within a fixed wall-clock budget
depends on both learning and system efficiency.
To this end, we co-design \textit{RRL-AC} with an
asynchronous learning pipeline, as illustrated in
Fig.~\ref{fig:architecture}.
The pipeline overlaps episode collection, data preparation,
and optimization to increase experience throughput
and sustain policy updates.
It also offloads frozen VLA computations and caches their
outputs for reuse, reducing learner-side computational
overhead, while residual-only parameter synchronization
enables rapid policy deployment.
Fig.~\ref{fig:system-characterization} quantifies the
resulting efficiency gains, with detailed measurement
protocols in~\appref{app:system-characterization}{S4}.

\input{figures/fig5}

\subsection{Asynchronous Execution and Experience Supply}
\label{sec:collection}
Online RL with heavyweight VLA policies incurs substantial
inference costs, while sequential action execution and
environment resets make experience collection time-consuming.
Synchronous execution therefore stalls optimization,
particularly when multiple collectors must complete
their episodes before learning resumes, as illustrated
in Fig.~\ref{fig:system-characterization}(a).

To increase experience throughput and sustain policy
updates, we decouple episode collection, data preparation,
policy optimization, and deployment, allowing them to
proceed concurrently without global barriers, as shown
in Fig.~\ref{fig:architecture}.
Off-policy learning accommodates this asynchronous execution
by enabling experience reuse across policy versions
without requiring collection under the latest policy.
Independent actor--collector replicas execute action
chunks and send completed episodes to a shared
preparation worker, called the drainer, which validates
trajectories and precomputes the frozen VLA representations
$x$ and BC proposals $\bar A$ shown in Fig.~\ref{fig:model-interface}.
This offloading allows the learner to focus on
residual actor--critic optimization.
Prepared frame-level records enter shared replay,
combining initial demonstrations $\mathcal D_0$
with online experience $\mathcal D_{\rm on}$.
Collectors can dynamically join or leave without
interrupting optimization, enabling flexible scaling
of collection.

\subsection{Computation Reuse and Efficient Data Access}
\label{sec:reuse}

Repeated VLA inference incurs substantial
overhead during policy optimization.
In \textit{RRL-AC}, freezing the base VLA enables the drainer to precompute
and cache representations $x(s)=[z(s);e(s)]$,
comprising pooled VLM features and encoded proprioception,
along with BC proposals $\bar A$.
The learner reuses these outputs from the replay buffer
for regularized residual learning.
Fig.~\ref{fig:system-characterization}(b) shows that
this approach increases learner throughput from
0.262 to 22.79 updates/s compared with repeated VLA
inference from raw images, while reducing peak allocated
GPU memory from 30.75 to 7.49 GiB.

Beyond computation reuse, learner throughput also depends
on batch preparation and data movement costs.
To examine their impact, we compare cached full VLM
tokens $F(s)$ with pooled features $z(s)$, reusing BC
proposals in both cases.
Despite eliminating repeated VLA inference,
loading and pooling full tokens on the learner
yields only 1.297 updates/s.
Full-token caching entails a 247$\times$ larger
per-observation payload and a 62.9$\times$
larger batch footprint than pooled-feature caching.
These results highlight the importance of reducing
data movement overhead alongside computation reuse.
Batch prefetching further overlaps preparation of the next
replay batch with ongoing optimization, increasing
learner throughput from 22.79 to 26.77 updates/s.

\subsection{Efficient Policy Synchronization}
\label{sec:deployment}

Faster synchronization enables subsequent episodes
to reflect recent policy updates.
To reduce learner-to-actor deployment overhead,
\textit{RRL-AC} synchronizes only the 2.91M residual
parameters, keeping the frozen VLA resident
on each actor server.
Compared with full action-head synchronization,
this reduces weight payload from 2.84 GB to 11.62 MB
and mean synchronization latency from 16.38 s to 77.3 ms (Fig.~\ref{fig:system-characterization}(c)).

Detailed protocols and additional results
for the overall infrastructure are provided
in~\appref{app:system-characterization}{S4}.

%% file: figures/fig5.tex
\begin{figure*}[t]
\centering
\includegraphics[width=\textwidth]{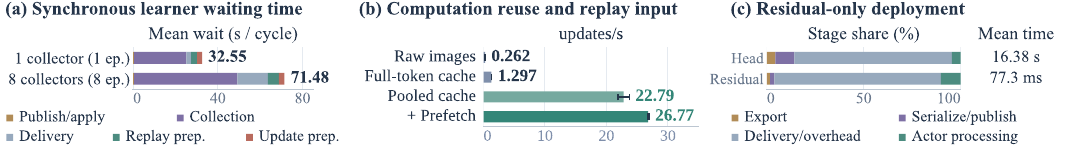}
\vspace{-0.6cm}
\caption{\textbf{Measured system efficiency.}
(a) Mean waiting time before learner updates resume
under synchronous execution.
(b) Learner throughput across replay configurations,
including batch prefetching.
(c) Mean synchronization latency and stage-wise breakdown
for full action-head and residual-only weight transfer.
}
\label{fig:system-characterization}
\vspace{-0.4cm}
\end{figure*}

%% file: sections/05_experiments.tex
\section{Experimental Results}
\label{sec:evaluation}

We evaluate \textit{RRL-AC} across a series of dexterous
manipulation experiments.
First, we compare policy improvement against pretrained BC
and representative online RL methods under matched
wall-clock and computational budgets.
We then examine the roles of individual regularization
components through ablations and learning-dynamics analyses.
Further experiments assess the effects of execution horizon
and experience collection scale on policy improvement.
Finally, we validate the applicability of \textit{RRL-AC}
on physical hardware.

\subsection{Simulation Experiments}
\label{sec:res-sim}

We evaluate policy improvement with \textit{RRL-AC}
on six dexterous manipulation tasks from
DexJoCo~\cite{dexjoco}: three single-arm tasks
(Click Mouse, Fold Glasses, and Pick Bucket)
and three bimanual tasks
(Microwave, Photograph, and Hanoi).
The single-arm and bimanual Panda--Allegro embodiments
have 22 and 44 action dimensions, respectively,
comprising end-effector position, rotation vector,
and 16 finger-joint targets per arm.
We set the execution horizon to $H=12$, yielding
264- and 528-dimensional action chunks.
All adaptation methods start from the same multi-task
GR00T N1.6 policy~\cite{groot}.

\begin{table}[t]
\centering\small
\caption{Baseline methods and their adaptation interfaces.}
\label{tab:baselines}
\vspace{-0.1cm}
\setlength{\tabcolsep}{4pt}
\begin{tabularx}{\columnwidth}{@{}lX@{}}
\toprule
Method & Adaptation interface \\
\midrule
EXPO-FT$^{*}$~\cite{dong2026expoft}
& Q-guided chunk editing and selection. \\
QC-FQL~\cite{li2025qchunking}
& Flow-regularized one-step chunk actor. \\
DSRL-NA~\cite{wagenmaker2025dsrl}
& Latent-noise adaptation with Q distillation. \\
RL Token~\cite{xu2026rlt}
& Reference-conditioned chunk actor. \\
\bottomrule
\end{tabularx}
\vspace{2pt}

\begin{minipage}{\columnwidth}
\footnotesize
$^{*}$For EXPO-FT, we omit base-policy updates and use only
Q-guided chunk editing and selection.
\end{minipage}
\vspace{-0.4cm}
\end{table}

\input{figures/fig6}
\input{figures/fig7}
\input{figures/fig8}

We compare representative online RL methods with
different adaptation interfaces, summarized in
Table~\ref{tab:baselines}.
All methods are trained for three hours with eight
parallel collectors using our asynchronous infrastructure
described in Sec.~\ref{sec:system}.
We evaluate the final checkpoints obtained at the end
of the three-hour training budget by task success rate,
with collection-time exploration disabled.
Experimental details are provided in Supplementary Material Secs.~S1-A, S1-B,
and S2.

Fig.~\ref{fig:dexjoco-interim} shows that \textit{RRL-AC}
consistently improves upon the pretrained BC policy across
all six single-arm and bimanual tasks, with gains varying
across tasks and BC performance.
While baseline methods achieve gains on some tasks,
they often remain near or fall substantially below BC performance.
The following ablation studies and learning-dynamics analyses
examine the roles of individual learning and regularization
components in the policy improvements achieved by \textit{RRL-AC}.

\subsection{Ablation Study}
\label{sec:res-mech}
\label{sec:6-B}
To assess the contributions of individual learning components in \textit{RRL-AC}, we construct eight variants (V1--V8). As their individual and combined effects may depend on the task and learning configuration, we examine three DexJoCo tasks using the setup in Sec.~\ref{sec:res-sim}. Fig.~\ref{fig:ablation-comparison} compares final-checkpoint success rates under a 3-hour wall-clock budget, while Fig.~\ref{fig:learning-diagnostics} analyzes the corresponding learning dynamics. Detailed configurations are provided in \appref{app:completed-ablations}{S1-C}.

\smallskip\noindent\textbf{Conservative critic regularization (V1).}
Removing conservative critic regularization (Sec.~\ref{sec:4-B}) from \textit{RRL-AC} (V1) reduces success rates across all three tasks.
Fig.~\ref{fig:learning-diagnostics}(a) examines the effect of regularization strength on critic learning.
Moderate regularization with $\alpha=0.1$ in Eq.~\eqref{eq:cql1}
suppresses the Q-value gap between policy and replay actions
while maintaining low TD error on replay actions, improving
success rates.
Stronger regularization with $\alpha=1$ further suppresses the gap but substantially increases TD error, degrading performance.
These results highlight the importance of balancing
Q-gap suppression with TD-target fitting on replay actions.

\smallskip\noindent\textbf{Prior-supported ensemble pessimism (V2--V4).}
Removing randomized priors (V2), pessimistic optimization (V3), or both (V4) from \textit{RRL-AC} (Sec.~\ref{sec:4-C}) reduces success rates across all three tasks.
Fig.~\ref{fig:learning-diagnostics}(b) shows that
V2--V4 exhibit rapidly increasing policy-action Q estimates
as actor updates begin after critic warmup, without
corresponding sustained gains in rollout success,
unlike \textit{RRL-AC}.
These results highlight the complementary roles of
randomized priors and pessimistic actor optimization
in regulating Q-guided policy updates.

\input{figures/fig9}

\smallskip\noindent\textbf{Adaptive residual regularization (V5--V6).}
Replacing adaptive residual regularization (Sec.~\ref{sec:4-D}) with fixed $\beta=3$ (V5) or $\beta=1$ (V6) reveals sensitivity to regularization strength.
The larger coefficient maintains near-BC performance on Microwave and Hanoi but substantially degrades Fold, while the smaller coefficient degrades performance across all three tasks.
Fig.~\ref{fig:learning-diagnostics}(c) shows that \textit{RRL-AC} increases $\beta$ following an initial displacement overshoot, then relaxes it once mean displacement $d_{\rm BC}$ falls below the budget $\epsilon$, keeping $d_{\rm BC}$ within the budget $\epsilon$.
In contrast, fixed $\beta=3$ produces a larger initial overshoot that may hinder policy recovery, while $\beta=1$ allows persistently large deviations from BC.
These results support adaptive residual anchoring,
which regulates policy deviation through an interpretable
displacement budget $\epsilon$ rather than a fixed
coefficient sensitive to evolving Q-value scales.

\smallskip\noindent\textbf{In-sample value bootstrapping (V7--V8).}
Replacing in-sample value bootstrapping (Sec.~\ref{sec:4-A}) with Q-bootstrapping (V7) reduces success rates across all three tasks relative to \textit{RRL-AC}.
Fig.~\ref{fig:learning-diagnostics}(d) shows that V7 maintains elevated Q-value estimates despite lower rollout success rates, indicating that higher estimated values do not necessarily translate into policy improvement.
V8 further removes all proposed regularization
mechanisms from V7, retaining only fixed BC anchoring
with $\beta=3$.
This substantial degradation in performance highlights the
complementary roles of in-sample bootstrapping and
the remaining regularization mechanisms.

Additional analyses of learned value functions,
their relationship to policy performance, and adaptive
residual regularization are provided in Supplementary
Material Sec.~S3.

\subsection{Sensitivity to Execution Horizon}
\label{sec:res-horizon}

To assess sensitivity to execution horizon $H$, which
affects chunk dimensionality and policy decision intervals,
we vary $H\in\{4,8,12,16\}$ on Microwave, yielding
176-, 352-, 528-, and 704-dimensional action chunks,
respectively.
We follow the setup in Sec.~\ref{sec:res-sim}.
Fig.~\ref{fig:execution-horizon}(a) shows that
\textit{RRL-AC} outperforms its corresponding BC policy
at every horizon, with gains of 13.0, 9.3, 12.7, and
10.0 percentage points, respectively.
In contrast, RL Token underperforms BC across all
horizons, dropping to 2.0\% success at $H=16$.
These results suggest that \textit{RRL-AC} maintains
consistent gains over BC across varying chunk
dimensions and execution intervals.

\subsection{Collection Scale and Policy Improvement}
\label{sec:res-cost}
Timely collection of fresh experience is essential for online policy improvement under a fixed wall-clock budget.
We vary the number of asynchronous collectors on the Fold Glasses task 
while keeping the learning configuration and the GPU
allocation for the learner and drainer fixed.
We also compare against synchronous execution to assess how synchronization bottlenecks affect experience supply and policy improvement.

Fig.~\ref{fig:fleet-data-supply}(b)--(d) show that scaling
the number of asynchronous collectors from one to eight
expands experience supply from 0.286M to 2.046M
transitions over three hours, with final-checkpoint
success rates increasing from 65.3\% to 85.0\%.
In contrast, eight synchronous collectors achieve only a 65.0\% success rate, comparable to a single asynchronous collector.
Synchronous execution yields approximately 0.65M
transitions, less than one-third of its asynchronous
counterpart, reflecting the synchronization overhead
measured in Fig.~\ref{fig:system-characterization}(a).
These results demonstrate the importance of asynchronous
execution in translating increased collection capacity
into policy improvement under a fixed wall-clock budget.
Collection settings and additional training statistics
are provided in Supplementary Material Sec.~S1-D.

\subsection{Real-World Validation}
\label{sec:real}
We validate \textit{RRL-AC} on a bimanual kettle assembly
and pouring task using two OpenArm manipulators equipped
with Tesollo DG-5F-S hands.
Following RL Token~\cite{xu2026rlt}, we focus online residual learning on the precision-critical assembly stage shown in steps 1 and 2 of Fig.~\ref{fig:real-world-overview}, where the pretrained BC policy frequently fails.
Successful assembly requires strainer insertion,
full lid seating without tilt, and withdrawal of both hands.
Visual observations consist exclusively of egocentric
RGB images from a head-mounted ZED Mini stereo camera.
The policy controls both wrist poses and finger joints
at 30 Hz with a per-step action dimension of $d=58$.
An execution horizon of $H=10$ yields 580-dimensional
action chunks.

Over approximately 150 minutes of online adaptation,
\textit{RRL-AC} collects 133,502 transitions across
200 episodes and performs 154,816 learner iterations.
Table~\ref{tab:real-kettle-outcomes} shows that the assembly success rate improves from 33.3\% with BC to 80.0\% with \textit{RRL-AC} over 30 trials per method.
Experimental and implementation details are provided
in Supplementary Material Sec.~S1-E.
These results validate the applicability of
\textit{RRL-AC} in improving dexterous bimanual manipulation policies through real-world online adaptation.
Complete task executions are shown in the supplementary video.

\input{tables/table2}

%% file: figures/fig6.tex
\begin{figure*}[t]
\centering
\includegraphics[width=\textwidth]{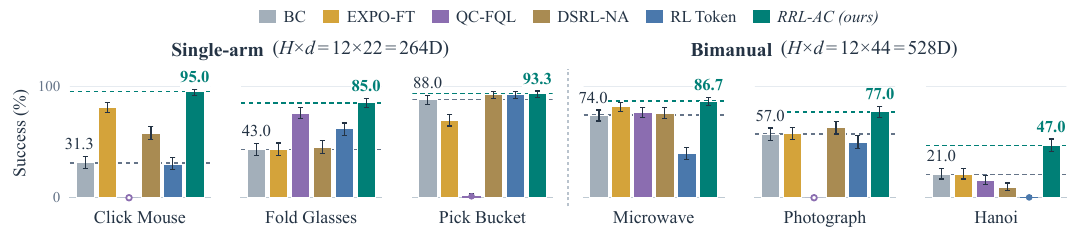}
\vspace{-0.8cm}
\caption{
\textbf{Policy improvement on DexJoCo single-arm and bimanual manipulation tasks.}
Each RL method is trained from the same BC policy for 3 hours
with eight parallel collectors using the asynchronous
infrastructure in Sec.~\ref{sec:system}.
Final checkpoints from two independent training seeds
are evaluated across 30 scene configurations, with 5 trials
per scene per checkpoint and 10 for BC, yielding 300 episodes
per method--task pair.
Repeated trials account for stochastic action sampling in
the base policy.
Error bars show 95\% Wilson CIs.
Hollow circles indicate zero success and filled dots
nonzero success rates below 2\%.
}
\label{fig:dexjoco-interim}
\vspace{-0.5cm}
\end{figure*}

%% file: figures/fig7.tex
\begin{figure}[t]
\centering
\includegraphics[width=\columnwidth]{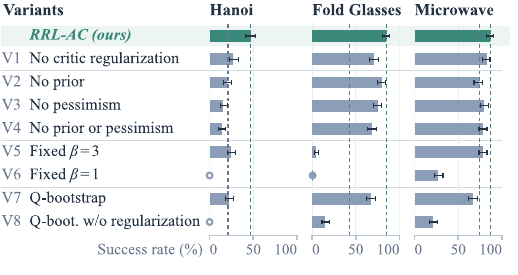}
\vspace{-0.84cm}
\caption{\textbf{Ablation studies.}
Success rates for eight variants
(V1--V8; Sec.~\ref{sec:res-mech}),
evaluated on Hanoi, Fold Glasses, and Microwave,
with 95\% Wilson CIs.
Gray and green dashed lines are BC and
\textit{RRL-AC} performance.
Hollow circles denote zero success, and filled dots
indicate nonzero success rates below 2\%.
}
\label{fig:ablation-comparison}
\end{figure}

%% file: figures/fig8.tex
\begin{figure}[t]
\centering
\includegraphics[width=\linewidth]{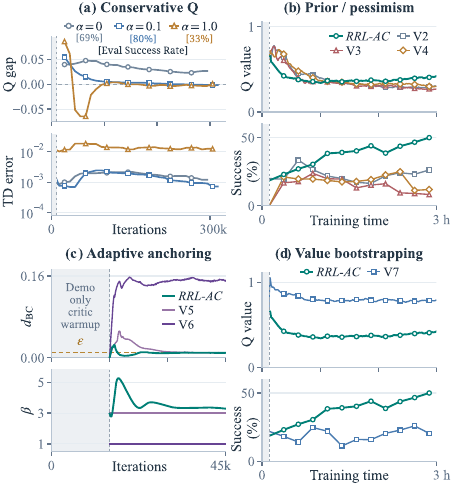}
\vspace{-0.63cm}
\caption{\textbf{Learning dynamics under component ablations.}
The variants (V1--V8) are described in Sec.~\ref{sec:res-mech}.
(a) Effects of conservative critic regularization on the Q-value gap and replay-action log-scale TD error.
(b) Q-value estimates and training-rollout success rates under prior and pessimism ablations.
(c) Mean BC displacement and regularization coefficient $\beta$ under adaptive and fixed anchoring; the horizontal dashed line marks the displacement budget $\epsilon=0.01$.
(d) Q estimates and rollout success rates with in-sample versus Q-bootstrapping.
Panel (a) reports results on Fold Glasses, and (b)--(d) on Hanoi.
Gray shading marks critic warmup, and vertical dashed lines its end.
}
\label{fig:learning-diagnostics}
\end{figure}

%% file: figures/fig9.tex
\begin{figure*}[t]
\centering
\includegraphics[width=\textwidth]{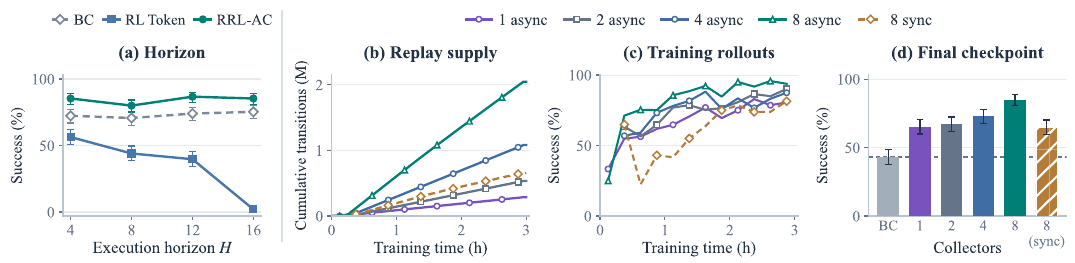}
\vspace{-0.6cm}
\caption{
\textbf{Execution horizon and collection scale experiments.}
\textbf{(a)} Final-checkpoint success rates across
execution horizons on the Microwave task.
\textit{RRL-AC} consistently improves over its paired
BC reference, while RL Token remains below BC
and degrades sharply to 2.0\% at $H=16$.
\textbf{(b--d)} Collection-scale comparison on
the Fold Glasses task over a 3-hour budget:
cumulative online transitions, training-rollout
success rate, and final-checkpoint success rate.
Scaling asynchronous collectors improves experience
supply and final-policy performance, whereas eight
synchronous collectors achieve success comparable
to a single asynchronous collector.
Error bars in (a) and (d) show 95\% Wilson CIs.
}
\label{fig:learning-factors}
\label{fig:execution-horizon}
\label{fig:fleet-data-supply}
\vspace{-0.3cm}
\end{figure*}

%% file: tables/table2.tex
\begin{table}[!t]
  \centering\small
  \caption{Kettle-assembly results over 30 trials per method.}
  \label{tab:real-kettle-outcomes}
  \definecolor{realresult}{HTML}{007F76}
  \setlength{\tabcolsep}{6pt}
  \renewcommand{\arraystretch}{1.12}
  \begin{tabular}{lcc}
    \toprule
    \textbf{Method} & \textbf{Success / trials} & \textbf{Rate} \\
    \midrule
    BC & 10/30 & 33.3\% \\
    \rowcolor{realresult!8}
    \textcolor{realresult}{\textbf{\textit{RRL-AC (ours)}}}
    & \textcolor{realresult}{24/30}
    & \textcolor{realresult}{\textbf{80.0\%}} \\
    \bottomrule
  \end{tabular}
  \vspace{0.2cm}
\end{table}

%% file: sections/06_discussion.tex
\section{Discussion}

\noindent\textbf{Value guidance.}
The residual actor optimizes policy actions using
action-value gradients, making reliable value guidance
essential for adaptation.
Fig.~\ref{fig:learning-diagnostics}(b,d) show that higher Q-value estimates do not necessarily translate into better rollout performance.
Although \textit{RRL-AC} mitigates unreliable value
propagation and exploitation of estimation errors, limited online
experience offers sparse coverage of high-dimensional
action spaces, making reliable action-value gradients
difficult to obtain.
Leveraging value and reward models pretrained on diverse human and robot data~\cite{ma2023vip,liang2026robometer} may improve value guidance and credit assignment in long-horizon tasks.

\smallskip\noindent\textbf{Informative exploration.}
As action-chunk dimensionality increases, unstructured exploration may become less effective at discovering beneficial coordinated corrections, particularly under sparse rewards.
This highlights the importance of informative experience collection beyond simply increasing interaction volume.
Building on agent-assisted failure monitoring and corrective learning~\cite{wang2026simpt,teng2026agenticteacher}, autonomous post-training could employ supervisory agents to detect stalled progress and generate targeted corrections.
Such approaches would require learning objectives that account for correction quality while permitting beneficial deviations from the pretrained BC policy.

\smallskip\noindent\textbf{Fleet-scale continual adaptation.}
Regularized residual learning in \textit{RRL-AC}
enables rapid and efficient local policy refinement
but limits the magnitude of policy deviations.
To extend adaptation beyond local refinement,
future infrastructure could support task- and robot-specific
residual adaptation, followed by centralized distillation
of learned corrections into a base VLA policy.
The updated base policy could then be redistributed
across the fleet for continued adaptation.
Such a framework must address correction quality,
catastrophic forgetting, and cross-embodiment
compatibility while preserving efficient local adaptation.

\section{Conclusion}

We presented \textit{RRL-AC}, an online residual RL framework combining regularized actor--critic learning with asynchronous infrastructure for reliable and efficient adaptation in high-dimensional action-chunk spaces.
By addressing the algorithmic challenges of unreliable
value estimation and unstable policy updates, as well as
system-level bottlenecks in experience collection,
computation, and communication, \textit{RRL-AC}
enables reliable adaptation within practical wall-clock
budgets.

Simulation experiments across six dexterous manipulation tasks demonstrate consistent improvements over pretrained BC policies and more reliable gains than baseline methods.
Ablations and learning-dynamics analyses support the complementary roles of the regularization components, while execution-horizon studies show consistent gains across varying action-chunk dimensions.
System profiling quantifies computational and communication efficiency gains, and collection-scale studies demonstrate how scalable asynchronous experience collection translates into policy improvement.
Finally, a real-world kettle assembly task demonstrates the applicability of \textit{RRL-AC} to dexterous bimanual manipulation.

These results underscore the importance of algorithmic reliability and system efficiency in online RL adaptation of action-chunk VLA policies with high-degree-of-freedom robots.

%% file: figures/figS1.tex
\begin{figure*}[t]
\centering
\includegraphics[width=0.96\textwidth]{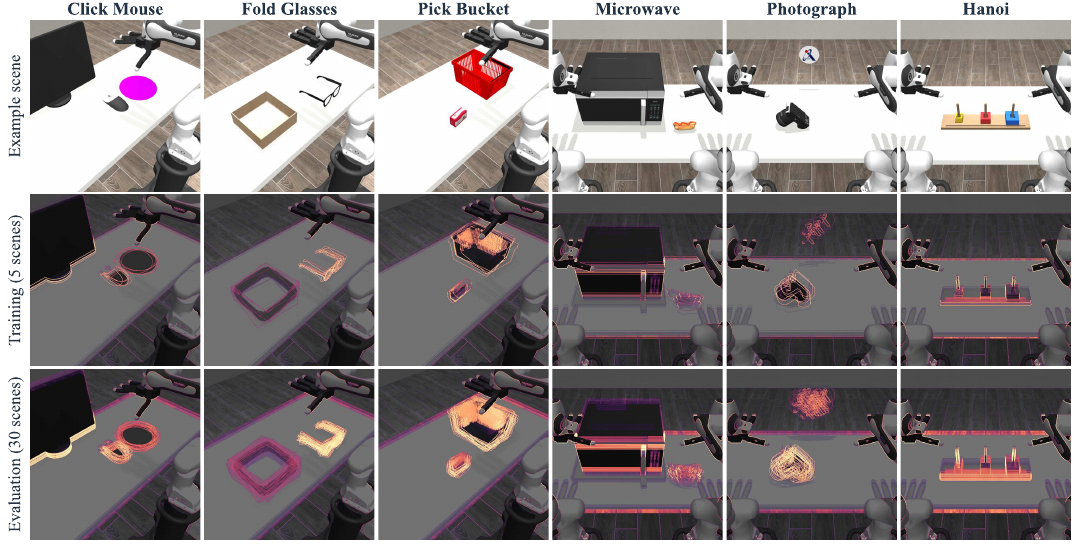}
\vspace{-0.3cm}
\caption{\textbf{Training and evaluation scenes in DexJoCo.}
Columns show the six manipulation tasks.
Rows show, respectively, an example initial observation
and maximum Scharr edge magnitudes across five training
and 30 evaluation scenes to visualize scene variations.}
\label{fig:dexjoco-scene-variation}
\vspace{-0.4cm}
\end{figure*}

%% file: figures/figS2.tex
\begin{figure*}[t]
\centering
\includegraphics[width=0.75\textwidth]{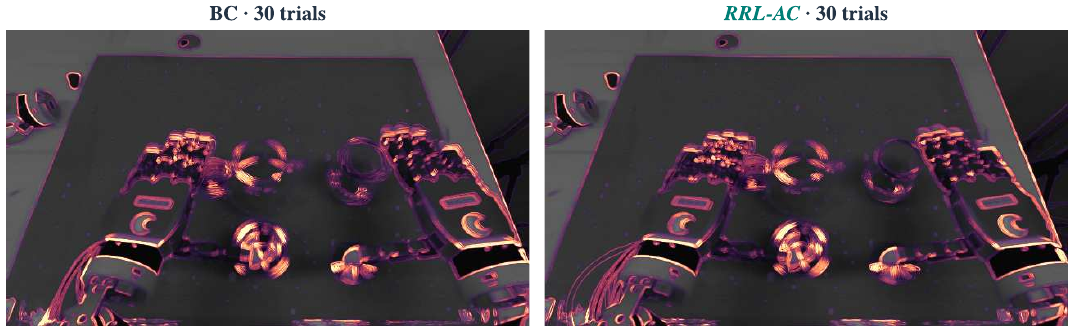}
\vspace{-0.2cm}
\caption{\textbf{Initial scenes in real-world kettle-assembly evaluation.}
Maximum Scharr edge magnitudes across the initial left-camera
frames of 30 trials per method visualize scene variations.}
\label{fig:real-initial-scenes}
\vspace{-0.4cm}
\end{figure*}

%% file: figures/figS3.tex
\begin{figure*}[t]
\centering
\includegraphics[width=0.97\textwidth]{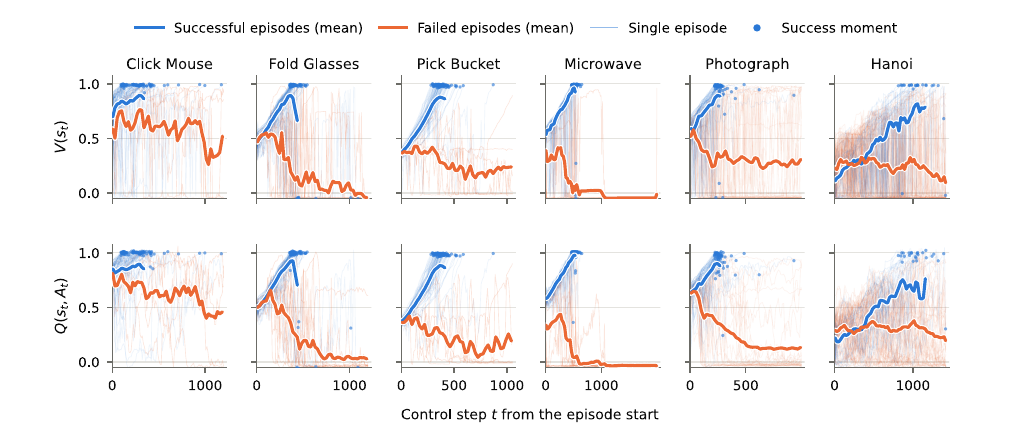}
\vspace{-0.5cm}
\caption{\textbf{Value estimates along evaluation episodes.}
Each task uses 90 diagnostic episodes with exploration disabled.
Rows show state values $V(s_t)$ and ensemble-mean action
values $Q(s_t,A_t)$ along recorded trajectories.
Thin lines represent individual episodes, while thick
blue and orange lines indicate the means of successful
and unsuccessful episodes, respectively.
Means are computed over 24-step bins with contributions
from at least three episodes and at least 25\% of the
corresponding outcome group.
Trajectories are aligned at the episode start, and dots
mark successful endpoints.}
\label{fig:qv-episode-traces}
\vspace{-0.3cm}
\end{figure*}

%% file: figures/figS6.tex
\begin{figure}[!t]
\centering
\includegraphics[width=\columnwidth]{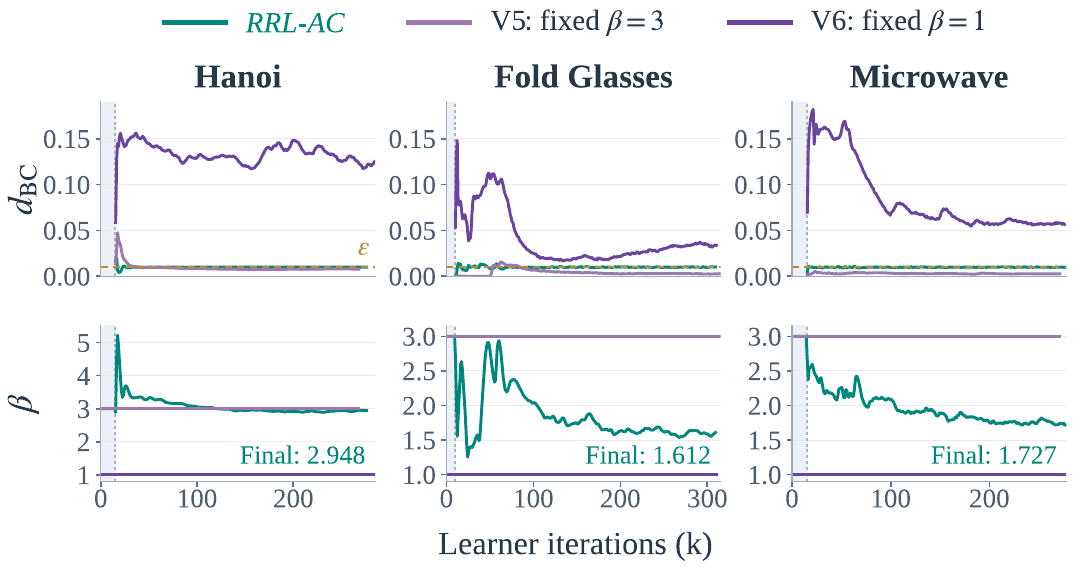}
\vspace{-0.6cm}
\caption{\textbf{Training dynamics of adaptive and fixed
residual regularization.}
Mean residual displacement $d_{\mathrm{BC}}$ (top) and
regularization coefficient $\beta$ (bottom).
The horizontal dashed line marks the budget
$\epsilon=0.01$, and shading denotes critic warmup.
Curves show medians over 1,000-iteration bins.}
\label{fig:adaptive-anchoring}
\vspace{-0.cm}
\end{figure}

%% file: figures/figS4.tex
\begin{figure*}[t]
\centering
\includegraphics[width=0.77\textwidth]{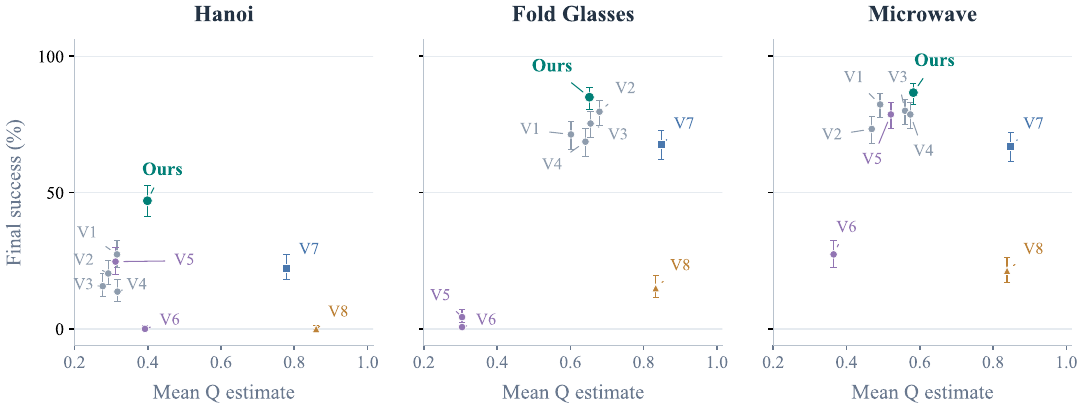}
\vspace{-0.1cm}
\caption{\textbf{Estimated Q-values and final-policy
success across ablation variants.}
Each Q estimate is the median of ensemble-mean Q-values
logged for actor-proposed action chunks on replay states
over the final 20\% of learner iterations.
Success rates are measured over 300 separate evaluation
episodes per configuration, with 95\% Wilson CIs.
Variant IDs follow \mainfig{fig:ablation-comparison}{7}.}
\label{fig:q-success-all-variants}
\vspace{-0.2cm}
\end{figure*}

%% file: figures/figS5.tex
\begin{figure*}[!t]
\centering
\includegraphics[width=0.8\textwidth]{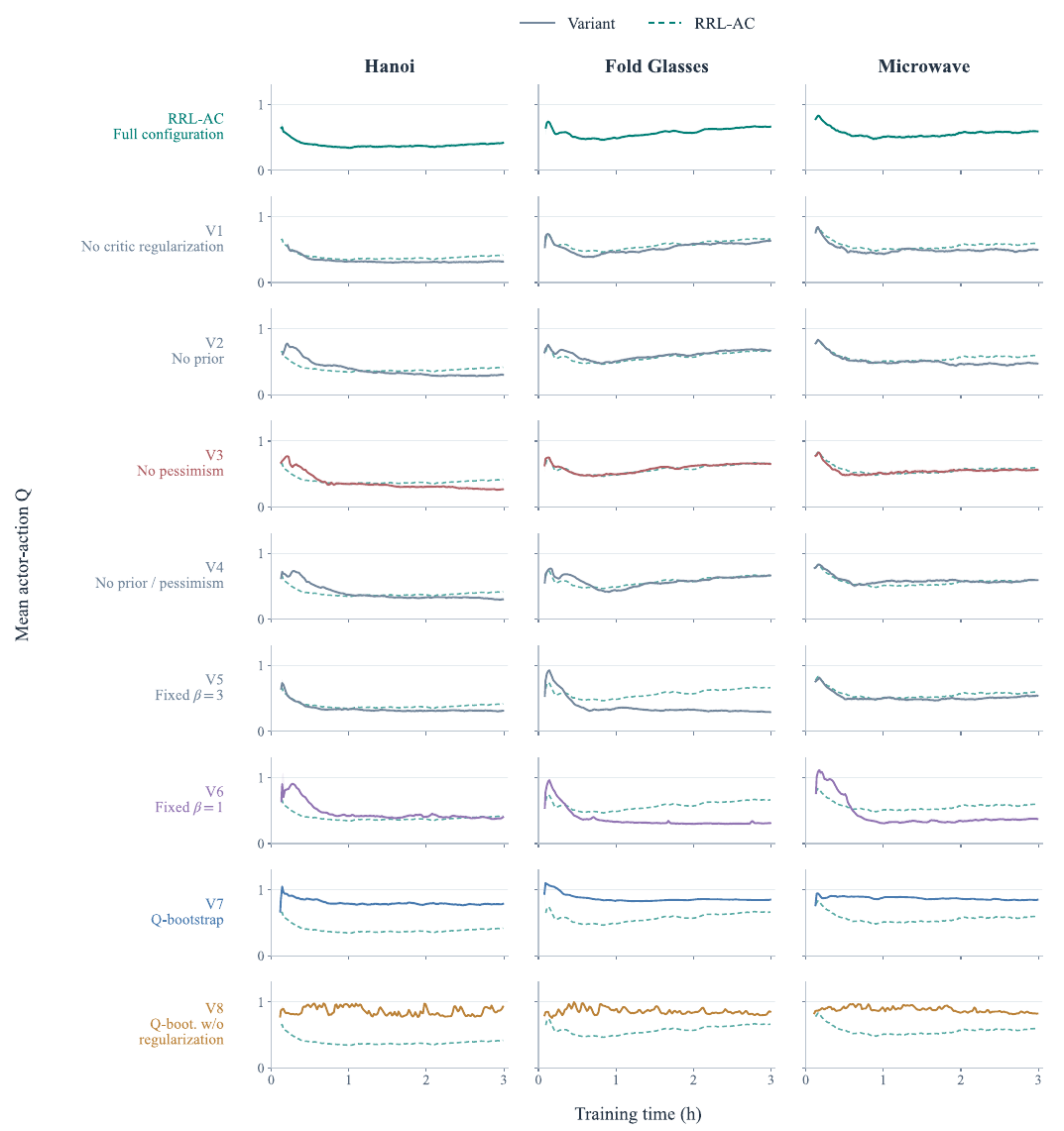}
\caption{\textbf{Evolution of policy-action Q-values during
online learning.}
Results are shown for all ablation variants on Hanoi,
Fold Glasses, and Microwave.
Variant IDs follow \mainfig{fig:ablation-comparison}{7}.
Solid curves show medians of ensemble-mean Q-values
for actor-proposed action chunks over 60-second bins.
Green dashed curves show the corresponding estimates
for \textit{RRL-AC}.
}
\label{fig:q-time-full}
\end{figure*}

%% file: figures/figS7.tex
\begin{figure}[!tbp]
\centering
\includegraphics[width=\columnwidth]{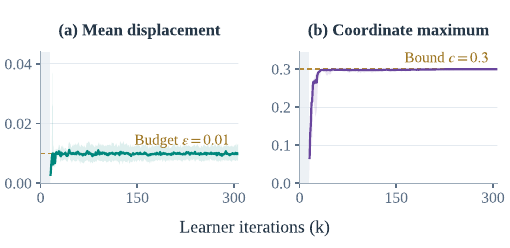}
\vspace{-0.7cm}
\caption{\textbf{Small mean displacement can coexist with
large individual corrections.}
Click Mouse training diagnostics in normalized action units:
(a) minibatch-mean displacement;
(b) maximum absolute residual correction across all
action coordinates and time steps within each minibatch.
Dashed lines mark the mean displacement budget
$\epsilon=0.01$ and coordinate-wise residual bound $c=0.3$.
Curves show medians over 1,000-iteration bins, with bands
indicating within-bin 5th--95th percentiles.}
\label{fig:residual-mean-max}
\end{figure}

%% file: references.bib
@IEEEtranBSTCTL{IEEEexample:BSTcontrol,
  ctluse_article_number = {yes},
  ctluse_url = {no},
  ctluse_forced_etal = {yes},
  ctlmax_names_forced_etal = {6},
  ctlnames_show_etal = {1},
}

@inproceedings{black2024pi0,
  author       = {Black, Kevin and
                  Brown, Noah and
                  Driess, Danny and
                  Esmail, Adnan and
                  Equi, Michael Robert and
                  Finn, Chelsea and
                  Fusai, Niccolo and
                  Groom, Lachy and
                  Hausman, Karol and
                  Ichter, Brian and
                  Jakubczak, Szymon and
                  Jones, Tim and
                  Ke, Liyiming and
                  Levine, Sergey and
                  Li-Bell, Adrian and
                  Mothukuri, Mohith and
                  Nair, Suraj and
                  Pertsch, Karl and
                  Shi, Lucy Xiaoyang and
                  Smith, Laura and
                  Tanner, James and
                  Vuong, Quan and
                  Walling, Anna and
                  Wang, Haohuan and
                  Zhilinsky, Ury},
  title        = {{$\pi_0$}: A Vision-Language-Action Flow Model for General Robot Control},
  booktitle    = {Proceedings of Robotics: Science and Systems (RSS)},
  year         = {2025},
  doi          = {10.15607/RSS.2025.XXI.010},
  url          = {https://www.roboticsproceedings.org/rss21/p010.html},
}

@article{kim2026rldx1,
  author       = {Kim, Dongyoung and
                  Jang, Huiwon and
                  Koo, Myungkyu and
                  Jang, Suhyeok and
                  Kim, Taeyoung and
                  Kim, Beomjun and
                  Yoon, Byungjun and
                  Jang, Changsung and
                  Choi, Daewon and
                  Han, Dongsu and
                  Lee, Donguk and
                  Kwon, Heeseung and
                  Jeon, Hojin and
                  Kang, Jaehyun and
                  Bae, Jaekyoung and
                  Lee, Jihyuk and
                  Lee, Jimin and
                  Won, John and
                  Ahn, Joonwoo and
                  Park, Junhyeong and
                  Sung, Junyoung and
                  Lee, Kyungmin and
                  Han, Minseong and
                  Yoon, Minsung and
                  Joo, Sejune and
                  Son, Seonil and
                  Park, Seungcheol and
                  Cho, Seunggeun and
                  Moon, Seungjun and
                  Kim, Seungku and
                  Dong, Yonghoon and
                  Cho, Yongjin and
                  Kim, Youngchan and
                  Kim, Chang Hwan and
                  Kim, Dohyeon and
                  Kim, Heecheol and
                  Lee, Heewon and
                  Ahn, Hensen and
                  Ryu, Hyungkyu and
                  Choi, Hyunsoo and
                  Shin, Hyunsoo and
                  Jung, Jaeheon and
                  Kim, Jaewoo and
                  Kim, Jinwook and
                  Chang, Joochul and
                  Kim, Joonsoo and
                  Park, Junghun and
                  Park, Jungwoo and
                  Cho, Junho and
                  Park, Junhyeok and
                  Lee, Junwon and
                  Lee, Kangwook and
                  Kim, Kwanghoon and
                  Choe, Kyoungwhan and
                  Bhadu, Manoj and
                  Oh, Nayoung and
                  Kim, Sangjun and
                  Kim, Sangwoo and
                  Shim, Seunghoon and
                  Kim, Seunghyun and
                  Lee, Seungjun and
                  Ka, Seungyup and
                  Yang, Sungryol and
                  Jung, Wook and
                  Shukla, Yashu and
                  Lee, Yeonjae and
                  Bae, Yeonwoo and
                  Shin, Jinwoo},
  title        = {{RLDX-1} Technical Report},
  journal      = {arXiv preprint arXiv:2605.03269},
  year         = {2026},
  url          = {https://arxiv.org/abs/2605.03269},
}

@article{groot,
  author       = {{NVIDIA} and
                  Bjorck, Johan and
                  Casta\~neda, Fernando and
                  Cherniadev, Nikita and
                  Da, Xingye and
                  Ding, Runyu and
                  Fan, Linxi "Jim" and
                  Fang, Yu and
                  Fox, Dieter and
                  Hu, Fengyuan and
                  Huang, Spencer and
                  Jang, Joel and
                  Jiang, Zhenyu and
                  Kautz, Jan and
                  Kundalia, Kaushil and
                  Lao, Lawrence and
                  Li, Zhiqi and
                  Lin, Zongyu and
                  Lin, Kevin and
                  Liu, Guilin and
                  Llontop, Edith and
                  Magne, Loic and
                  Mandlekar, Ajay and
                  Narayan, Avnish and
                  Nasiriany, Soroush and
                  Reed, Scott and
                  Tan, You Liang and
                  Wang, Guanzhi and
                  Wang, Zu and
                  Wang, Jing and
                  Wang, Qi and
                  Xiang, Jiannan and
                  Xie, Yuqi and
                  Xu, Yinzhen and
                  Xu, Zhenjia and
                  Ye, Seonghyeon and
                  Yu, Zhiding and
                  Zhang, Ao and
                  Zhang, Hao and
                  Zhao, Yizhou and
                  Zheng, Ruijie and
                  Zhu, Yuke},
  title        = {{GR00T N1}: An Open Foundation Model for Generalist Humanoid Robots},
  journal      = {arXiv preprint arXiv:2503.14734},
  year         = {2025},
  url          = {https://arxiv.org/abs/2503.14734},
}

@inproceedings{zhao2023act,
  author       = {Zhao, Tony Z. and
                  Kumar, Vikash and
                  Levine, Sergey and
                  Finn, Chelsea},
  title        = {Learning Fine-Grained Bimanual Manipulation with Low-Cost Hardware},
  booktitle    = {Proceedings of Robotics: Science and Systems (RSS)},
  year         = {2023},
  doi          = {10.15607/RSS.2023.XIX.016},
  url          = {https://www.roboticsproceedings.org/rss19/p016.html},
}

@inproceedings{lazzati2026does,
  author       = {Lazzati, Filippo and
                  Stachowicz, Kyle and
                  Chen, William and
                  Metelli, Alberto Maria and
                  Wagenmaker, Andrew and
                  Levine, Sergey},
  title        = {Why Does Action Chunking Improve Behavioral Cloning Performance in Robotic Control?},
  booktitle    = {Proceedings of the Conference on Robot Learning (CoRL)},
  year         = {2026},
  url          = {https://openreview.net/forum?id=u56Z5KqtkI},
}

@article{pirl,
  author       = {Chen, Kang and
                  Liu, Zhihao and
                  Zhang, Tonghe and
                  Guo, Zhen and
                  Xu, Si and
                  Lin, Hao and
                  Zang, Hongzhi and
                  Li, Xiang and
                  Wei, Bingwen and
                  Zhou, Jiakai and
                  Zhang, Quanlu and
                  Yu, Zhaofei and
                  Fan, Guoliang and
                  Huang, Tiejun and
                  Wang, Yu and
                  Yu, Chao},
  title        = {{$\pi_{\mathrm{RL}}$}: Online {RL} Fine-tuning for Flow-based Vision-Language-Action Models},
  journal      = {arXiv preprint arXiv:2510.25889},
  year         = {2025},
  url          = {https://arxiv.org/abs/2510.25889v3},
}

@inproceedings{wang2026lwd,
  author       = {Wang, Yi and
                  Li, Xinchen and
                  Xie, Pengwei and
                  Yang, Pu and
                  Nie, Buqing and
                  Cai, Yunuo and
                  Zhang, Qinglin and
                  Qu, Chendi and
                  Wu, Jeffrey and
                  Song, Jianheng and
                  Ren, Xinlin and
                  Huang, Jingshun and
                  Pan, Mingjie and
                  Feng, Siyuan and
                  Chen, Zhi and
                  Luo, Jianlan},
  title        = {Learning While Deploying: Fleet-Scale Reinforcement Learning for Generalist Robot Policies},
  booktitle    = {Proceedings of the Conference on Robot Learning (CoRL)},
  year         = {2026},
  url          = {https://openreview.net/forum?id=656PH9MVla},
}

@inproceedings{yuan2025policydecorator,
  author       = {Yuan, Xiu and
                  Mu, Tongzhou and
                  Tao, Stone and
                  Fang, Yunhao and
                  Zhang, Mengke and
                  Su, Hao},
  title        = {Policy Decorator: Model-Agnostic Online Refinement for Large Policy Model},
  booktitle    = {Proceedings of the International Conference on Learning Representations (ICLR)},
  year         = {2025},
  url          = {https://proceedings.iclr.cc/paper_files/paper/2025/hash/45c361d4117d598d4bb6568b407e9ac9-Abstract-Conference.html},
}

@inproceedings{ankile2025resfit,
  author       = {Ankile, Lars and
                  Jiang, Zhenyu and
                  Duan, Rocky and
                  Shi, Guanya and
                  Abbeel, Pieter and
                  Nagabandi, Anusha},
  title        = {Residual Off-Policy {RL} for Finetuning Behavior Cloning Policies},
  booktitle    = {Proceedings of the IEEE International Conference on Robotics and Automation (ICRA)},
  year         = {2026},
  url          = {https://dblp.org/rec/conf/icra/AnkileJDSAN26},
}

@inproceedings{li2025qchunking,
  author       = {Li, Qiyang and
                  Zhou, Zhiyuan (Paul) and
                  Levine, Sergey},
  title        = {Reinforcement Learning with Action Chunking},
  booktitle    = {Advances in Neural Information Processing Systems (NeurIPS)},
  volume       = {38},
  year         = {2025},
  doi          = {10.52202/085713-1856},
  url          = {https://proceedings.neurips.cc/paper_files/paper/2025/hash/50348e8f9aef984abe0ea1ec2a326f78-Abstract-Conference.html},
}

@inproceedings{otto2025vlearn,
  author       = {Otto, Fabian and
                  Becker, Philipp and
                  Ngo, Vien Anh and
                  Neumann, Gerhard},
  title        = {Efficient Off-Policy Learning for High-Dimensional Action Spaces},
  booktitle    = {Proceedings of the International Conference on Learning Representations (ICLR)},
  year         = {2025},
  url          = {https://proceedings.iclr.cc/paper_files/paper/2025/hash/ea491e2d1c46686b8db5cd11154f5d2c-Abstract-Conference.html},
}

@article{luo2026exrl,
  author       = {Luo, Xu and
                  Yang, Jiaying and
                  Wu, Hao and
                  Xie, Junlin and
                  Hong, Zijin and
                  Zhang, Ji and
                  Gao, Lianli and
                  Song, Jingkuan},
  title        = {{ExRL}: Sample-Efficient Online Adaptation of Long-Chunk Policies via Execution Length Control},
  journal      = {arXiv preprint arXiv:2611.13482},
  year         = {2026},
  url          = {https://arxiv.org/abs/2611.13482},
}

@inproceedings{fujimoto2018td3,
  author       = {Fujimoto, Scott and
                  van Hoof, Herke and
                  Meger, David},
  title        = {Addressing Function Approximation Error in Actor-Critic Methods},
  booktitle    = {Proceedings of the International Conference on Machine Learning (ICML)},
  series       = {Proceedings of Machine Learning Research},
  volume       = {80},
  year         = {2018},
  publisher    = {PMLR},
  url          = {https://proceedings.mlr.press/v80/fujimoto18a.html},
}

@inproceedings{fujimoto2019bcq,
  author       = {Fujimoto, Scott and
                  Meger, David and
                  Precup, Doina},
  title        = {Off-Policy Deep Reinforcement Learning without Exploration},
  booktitle    = {Proceedings of the International Conference on Machine Learning (ICML)},
  series       = {Proceedings of Machine Learning Research},
  volume       = {97},
  year         = {2019},
  publisher    = {PMLR},
  url          = {https://proceedings.mlr.press/v97/fujimoto19a.html},
}

@inproceedings{ma2026dawn,
  author       = {Ma, Guozheng and
                  Li, Lu and
                  Wang, Haoyu and
                  Liu, Zixuan and
                  Bacon, Pierre-Luc and
                  Tao, Dacheng},
  title        = {What Makes Value Learning Efficient in Residual Reinforcement Learning?},
  booktitle    = {Proceedings of the International Conference on Machine Learning (ICML)},
  series       = {Proceedings of Machine Learning Research},
  volume       = {306},
  year         = {2026},
  publisher    = {PMLR},
  url          = {https://proceedings.mlr.press/v306/ma26s.html},
}

@inproceedings{guan2026rlvla3,
  author       = {Sun, Haoran and
                  Guo, Yongjian and
                  Guan, Zhong and
                  Di, Shuai and
                  Bai, Xiaodong and
                  Long, Jing and
                  Zhao, Tianyun and
                  Luo, Mingxi and
                  Deng, Xiaotie and
                  Chu, Xu and
                  Zhao, Hongke and
                  Wu, Likang and
                  Xiao, Xi and
                  Wen, Sheng and
                  Gong, Yicheng and
                  Xiong, Junwu},
  title        = {{RL-VLA$^3$}: A Flexible and Asynchronous Reinforcement Learning Framework for {VLA} Training},
  booktitle    = {Proceedings of the Conference on Language Modeling (COLM)},
  year         = {2026},
  url          = {https://openreview.net/forum?id=fxztBqJunO},
}

@inproceedings{kumar2020cql,
  author       = {Kumar, Aviral and
                  Zhou, Aurick and
                  Tucker, George and
                  Levine, Sergey},
  title        = {Conservative {Q}-Learning for Offline Reinforcement Learning},
  booktitle    = {Advances in Neural Information Processing Systems (NeurIPS)},
  volume       = {33},
  year         = {2020},
  url          = {https://proceedings.neurips.cc/paper_files/paper/2020/hash/0d2b2061826a5df3221116a5085a6052-Abstract.html},
}

@inproceedings{osband2018randomizedprior,
  author       = {Osband, Ian and
                  Aslanides, John and
                  Cassirer, Albin},
  title        = {Randomized Prior Functions for Deep Reinforcement Learning},
  booktitle    = {Advances in Neural Information Processing Systems (NeurIPS)},
  volume       = {31},
  year         = {2018},
  url          = {https://proceedings.neurips.cc/paper_files/paper/2018/hash/5a7b238ba0f6502e5d6be14424b20ded-Abstract.html},
}

@article{dexjoco,
  author       = {Wang, Hanwen and
                  Zhao, Weizhi and
                  Wang, Xiangyu and
                  Huang, Siyuan and
                  Lin, He and
                  Zheng, Boyuan and
                  Xu, Rongtao and
                  Wang, Gang and
                  Mu, Yao and
                  Wang, He and
                  Fan, Lue and
                  Li, Hongsheng and
                  Zhang, Zhaoxiang and
                  Tan, Tieniu},
  title        = {{DexJoCo}: A Benchmark and Toolkit for Task-Oriented Dexterous Manipulation on {MuJoCo}},
  journal      = {arXiv preprint arXiv:2605.16257},
  year         = {2026},
  url          = {https://arxiv.org/abs/2605.16257},
}

@inproceedings{amin2025recap,
  author       = {Amin, Ali and
                  Aniceto, Raichelle and
                  Balakrishna, Ashwin and
                  Black, Kevin and
                  Conley, Ken and
                  Connors, Grace B. and
                  Darpinian, James and
                  Dhabalia, Karan and
                  Di Carlo, Jared and
                  Driess, Danny and
                  Equi, Michael Robert and
                  Esmail, Adnan and
                  Fang, Yunhao and
                  Finn, Chelsea and
                  Glossop, Catherine and
                  Godden, Thomas and
                  Goryachev, Ivan and
                  Groom, Lachy and
                  Hancock, Hunter and
                  Hausman, Karol and
                  Hussein, Gashon and
                  Ichter, Brian and
                  Jakubczak, Szymon and
                  Jen, Rowan and
                  Jones, Tim and
                  Katz, Benjamin and
                  Ke, Liyiming and
                  Kuchi, Chandra and
                  Lamb, Marinda and
                  Leblanc, Devin and
                  Levine, Sergey and
                  Li-Bell, Adrian and
                  Lu, Yao and
                  Mano, Vishnu and
                  Mothukuri, Mohith and
                  Nair, Suraj and
                  Pertsch, Karl and
                  Ren, Allen Z. and
                  Sharma, Charvi and
                  Shi, Lucy Xiaoyang and
                  Smith, Laura and
                  Springenberg, Jost Tobias and
                  Stachowicz, Kyle and
                  Stoeckle, Will and
                  Swerdlow, Alexander and
                  Tanner, James and
                  Torne, Marcel and
                  Vuong, Quan and
                  Walling, Anna and
                  Wang, Haohuan and
                  Williams, Blake and
                  Yoo, Sukwon and
                  Yu, Lili and
                  Zhilinsky, Ury and
                  Zhou, Zhiyuan},
  title        = {{$\pi^{*}_{0.6}$}: a {VLA} That Learns From Experience},
  booktitle    = {Proceedings of Robotics: Science and Systems (RSS)},
  year         = {2026},
  doi          = {10.15607/RSS.2026.XXII.087},
  url          = {https://www.roboticsproceedings.org/rss22/p087.html},
}

@inproceedings{li2026qam,
  author       = {Li, Qiyang and
                  Levine, Sergey},
  title        = {{Q}-Learning with Adjoint Matching},
  booktitle    = {Proceedings of the International Conference on Learning Representations (ICLR)},
  year         = {2026},
  url          = {https://proceedings.iclr.cc/paper_files/paper/2026/hash/0f85efb1e7545dc35a1b5e4d45aaf3c2-Abstract-Conference.html},
}

@inproceedings{dong2026trqam,
  author       = {Dong, Yonghoon and
                  Lee, Kyungmin and
                  Kim, Changyeon and
                  Kim, Jaehyuk and
                  Shin, Jinwoo},
  title        = {Trust Region {Q} Adjoint Matching},
  booktitle    = {Advances in Neural Information Processing Systems (NeurIPS)},
  year         = {2026},
  url          = {https://arxiv.org/abs/2605.27079},
}

@article{dong2026sqam,
  author       = {Dong, Yonghoon and
                  Yoon, Minsung and
                  Kim, Jaehyuk and
                  Park, Jungwoo and
                  Kim, Changyeon and
                  Shin, Jinwoo},
  title        = {{Q}-Learning with Scalar Adjoint Matching},
  journal      = {arXiv preprint arXiv:2610.10437},
  year         = {2026},
  url          = {https://arxiv.org/abs/2610.10437},
}

@inproceedings{wagenmaker2025dsrl,
  author       = {Wagenmaker, Andrew and
                  Zhang, Yunchu and
                  Nakamoto, Mitsuhiko and
                  Park, Seohong and
                  Yagoub, Waleed and
                  Nagabandi, Anusha and
                  Gupta, Abhishek and
                  Levine, Sergey},
  title        = {Steering Your Diffusion Policy with Latent Space Reinforcement Learning},
  booktitle    = {Proceedings of the Conference on Robot Learning (CoRL)},
  series       = {Proceedings of Machine Learning Research},
  volume       = {305},
  year         = {2025},
  publisher    = {PMLR},
  url          = {https://proceedings.mlr.press/v305/wagenmaker25a.html},
}

@inproceedings{xu2026rlt,
  author       = {Xu, Charles and
                  Springenberg, Jost Tobias and
                  Equi, Michael Robert and
                  Amin, Ali and
                  Esmail, Adnan and
                  Levine, Sergey and
                  Ke, Liyiming},
  title        = {{RL Token}: Bootstrapping Online {RL} with Vision-Language-Action Models},
  booktitle    = {Proceedings of the Conference on Robot Learning (CoRL)},
  year         = {2026},
  url          = {https://arxiv.org/abs/2604.23073},
}

@inproceedings{dong2026expoft,
  author       = {Dong, Perry and
                  Hung, Kuo-Han and
                  Gao, Tian and
                  Sadigh, Dorsa and
                  Finn, Chelsea},
  title        = {{EXPO-FT}: Sample-Efficient Reinforcement Learning Finetuning for Vision-Language-Action Models},
  booktitle    = {Proceedings of the Conference on Robot Learning (CoRL)},
  year         = {2026},
  url          = {https://arxiv.org/abs/2605.25477},
}

@inproceedings{nagy2026sear,
  author       = {Nagy, C. F. Maximilian and
                  Celik, Onur and
                  Gospodinov, Emiliyan and
                  Seligmann, Florian and
                  Liao, Weiran and
                  Kaushik, Aryan and
                  Neumann, Gerhard},
  title        = {{SEAR}: Sample Efficient Action Chunking Reinforcement Learning},
  booktitle    = {Advances in Neural Information Processing Systems (NeurIPS)},
  year         = {2026},
  url          = {https://openreview.net/forum?id=bTE6KrCVKn},
}

@article{chen2026bora,
  author       = {Chen, Zhongxi and
                  Han, Yifan and
                  Qiu, Bin and
                  Gao, Zhangliang and
                  Shao, Yanming and
                  Liu, Huanming and
                  Xu, Congsheng and
                  Chen, Xiaoyu and
                  Ye, Xingyu and
                  Mu, Yao and
                  Lian, Wenzhao},
  title        = {{BORA}: Bridging Offline Reinforcement Learning and Online Residual Adaptation for Real-World Dexterous {VLA} Models},
  journal      = {arXiv preprint arXiv:2605.30226},
  year         = {2026},
  url          = {https://arxiv.org/abs/2605.30226v3},
}

@article{wang2026qvgm,
  title        = {{Q-VGM}: {Q}-Guided Value-Gradient Matching for Offline-to-Online {RL} of Flow-Matching {VLA} Policies},
  author  = {Wang, Ziqian and Zhang, Rui and Sun, Jiayu and Liu, Yitian and
             Mao, Xingjian and Wang, Minqian and Mu, Yao},
  journal = {arXiv preprint arXiv:2606.08015},
  year    = {2026},
}

@inproceedings{hahn2026acppo,
  author       = {Hahn, Sanghyun and
                  Choi, Jonghyun},
  title        = {Action Chunking Proximal Policy Optimization with Feedback Correction},
  booktitle    = {Advances in Neural Information Processing Systems (NeurIPS)},
  year         = {2026},
  url          = {https://arxiv.org/abs/2609.36250},
}

@inproceedings{kostrikov2021iql,
  author       = {Kostrikov, Ilya and
                  Nair, Ashvin and
                  Levine, Sergey},
  title        = {Offline Reinforcement Learning with Implicit {Q}-Learning},
  booktitle    = {Proceedings of the International Conference on Learning Representations (ICLR)},
  year         = {2022},
  url          = {https://openreview.net/forum?id=68n2s9ZJWF8},
}

@inproceedings{nakamoto2024calqlcalibratedofflinerl,
  author       = {Nakamoto, Mitsuhiko and
                  Zhai, Simon and
                  Singh, Anikait and
                  Sobol Mark, Max and
                  Ma, Yi and
                  Finn, Chelsea and
                  Kumar, Aviral and
                  Levine, Sergey},
  title        = {{Cal-QL}: Calibrated Offline {RL} Pre-Training for Efficient Online Fine-Tuning},
  booktitle    = {Advances in Neural Information Processing Systems (NeurIPS)},
  volume       = {36},
  year         = {2023},
  doi          = {10.52202/075280-2719},
  url          = {https://proceedings.neurips.cc/paper_files/paper/2023/hash/c44a04289beaf0a7d968a94066a1d696-Abstract-Conference.html},
}

@inproceedings{ghasemipour2022pessimisticestimatinguncertaintiesoffline,
 author = {Ghasemipour, Kamyar and Gu, Shixiang (Shane) and Nachum, Ofir},
 booktitle = {Advances in Neural Information Processing Systems (NeurIPS)},
 doi = {10.52202/068431-1328},
 title = {Why So Pessimistic? Estimating Uncertainties for Offline {RL} through Ensembles, and Why Their Independence Matters},
 url = {https://proceedings.neurips.cc/paper_files/paper/2022/file/7423902b5534e2b267438c85444a54b1-Paper-Conference.pdf},
 volume = {35},
 year = {2022},
}

@inproceedings{horgan2018distributed,
  author       = {Horgan, Dan and
                  Quan, John and
                  Budden, David and
                  Barth-Maron, Gabriel and
                  Hessel, Matteo and
                  van Hasselt, Hado and
                  Silver, David},
  title        = {Distributed Prioritized Experience Replay},
  booktitle    = {Proceedings of the International Conference on Learning Representations (ICLR)},
  year         = {2018},
  url          = {https://openreview.net/forum?id=H1Dy---0Z},
}

@inproceedings{kalashnikov2018qtopt,
  author       = {Kalashnikov, Dmitry and
                  Irpan, Alex and
                  Pastor, Peter and
                  Ibarz, Julian and
                  Herzog, Alexander and
                  Jang, Eric and
                  Quillen, Deirdre and
                  Holly, Ethan and
                  Kalakrishnan, Mrinal and
                  Vanhoucke, Vincent and
                  Levine, Sergey},
  title        = {Scalable Deep Reinforcement Learning for Vision-Based Robotic Manipulation},
  booktitle    = {Proceedings of the Conference on Robot Learning (CoRL)},
  series       = {Proceedings of Machine Learning Research},
  volume       = {87},
  year         = {2018},
  publisher    = {PMLR},
  url          = {https://proceedings.mlr.press/v87/kalashnikov18a.html},
}

@inproceedings{yu2025rlinf,
  author       = {Yu, Chao and
                  Wang, Yuanqing and
                  Guo, Zhen and
                  Lin, Hao and
                  Xu, Si and
                  Zang, Hongzhi and
                  Zhang, Quanlu and
                  Wu, Yongji and
                  Zhu, Chunyang and
                  Hu, Junhao and
                  Huang, Zixiao and
                  Wei, Mingjie and
                  Xie, Yuqing and
                  Yang, Ke and
                  Dai, Bo and
                  Xu, Zhexuan and
                  Du, Jiakun and
                  Wang, Xiangyuan and
                  Fu, Xu and
                  Shi, Letong and
                  Liu, Zhihao and
                  Chen, Kang and
                  Liu, Weilin and
                  Liu, Gang and
                  Li, Boxun and
                  Yang, Jianlei and
                  Yang, Zhi and
                  Dai, Guohao and
                  Wang, Yu},
  title        = {{RLinf}: Flexible and Efficient Large-Scale Reinforcement Learning via Macro-to-Micro Flow Transformation},
  booktitle    = {Proceedings of the 20th {USENIX} Symposium on Operating Systems Design and Implementation (OSDI)},
  year         = {2026},
  publisher    = {USENIX Association},
  isbn         = {978-1-939133-55-7},
  url          = {https://www.usenix.org/conference/osdi26/presentation/yu-chao},
}

@article{precision,
  author       = {Su, Chenyu and
                  Shen, Zhaolong and
                  Qian, Yuan and
                  Qian, Chen and
                  Zhang, Rui and
                  Yan, Feng and
                  Chen, Weixing and
                  Zhang, Fei and
                  Wang, Jiamin and
                  Cong, Shuang and
                  Shang, Weiwei},
  title        = {{VLA-Precision}: Asymmetric Co-Bootstrapping for Efficient Real-World Online {RL} of Vision-Language-Action Models},
  journal      = {arXiv preprint arXiv:2609.04355},
  year         = {2026},
  url          = {https://arxiv.org/abs/2609.04355v3},
}

@inproceedings{an2021edac,
  author       = {An, Gaon and
                  Moon, Seungyong and
                  Kim, Jang-Hyun and
                  Song, Hyun Oh},
  title        = {Uncertainty-Based Offline Reinforcement Learning with Diversified {Q}-Ensemble},
  booktitle    = {Advances in Neural Information Processing Systems (NeurIPS)},
  volume       = {34},
  year         = {2021},
  url          = {https://proceedings.neurips.cc/paper_files/paper/2021/hash/3d3d286a8d153a4a58156d0e02d8570c-Abstract.html},
}

@inproceedings{ma2023vip,
  author       = {Ma, Yecheng Jason and
                  Sodhani, Shagun and
                  Jayaraman, Dinesh and
                  Bastani, Osbert and
                  Kumar, Vikash and
                  Zhang, Amy},
  title        = {{VIP}: Towards Universal Visual Reward and Representation via Value-Implicit Pre-Training},
  booktitle    = {Proceedings of the International Conference on Learning Representations (ICLR)},
  year         = {2023},
  url          = {https://openreview.net/forum?id=YJ7o2wetJ2},
}

@inproceedings{liang2026robometer,
  author       = {Liang, Anthony and
                  Korkmaz, Yigit and
                  Zhang, Jiahui and
                  Hwang, Minyoung and
                  Anwar, Abrar and
                  Kaushik, Sidhant and
                  Shah, Aditya and
                  Huang, Alex S. and
                  Zettlemoyer, Luke and
                  Fox, Dieter and
                  Xiang, Yu and
                  Li, Anqi and
                  Bobu, Andreea and
                  Gupta, Abhishek and
                  Tu, Stephen and
                  Biyik, Erdem and
                  Zhang, Jesse},
  title        = {{Robometer}: Scaling General-Purpose Robotic Reward Models via Trajectory Comparisons},
  booktitle    = {Proceedings of Robotics: Science and Systems (RSS)},
  year         = {2026},
  doi          = {10.15607/RSS.2026.XXII.140},
  url          = {https://roboticsproceedings.org/rss22/p140.html},
}

@article{wang2026simpt,
  author       = {Wang, Caicheng and
                  Ye, Zipeng and
                  Zhou, Zhexuan and
                  Huang, Zilong and
                  Zhang, Xi and
                  Xie, Yuchen},
  title        = {{SimPT}: An Automated Simulation Framework for Intervention-Based {VLA} Post-Training},
  journal      = {arXiv preprint arXiv:2610.29161},
  year         = {2026},
  url          = {https://arxiv.org/abs/2610.29161},
}

@article{teng2026agenticteacher,
  author       = {Teng, Gongyue and
                  Xie, Yuqing and
                  Zhang, Yixian and
                  Gao, Feng and
                  Yu, Shu'ang and
                  Rao, Jiaji and
                  Wang, Sukai and
                  Ren, Guanghui and
                  Zhang, Ya and
                  Yao, Maoqing and
                  Wang, Yu and
                  Yu, Chao and
                  Chen, Xinlei},
  title        = {{Agentic-Teacher}: An Agentic Data Engine for Failure-Driven {VLA} Post-Training},
  journal      = {arXiv preprint arXiv:2611.17394},
  year         = {2026},
  url          = {https://arxiv.org/abs/2611.17394},
}
